\documentclass[sigconf]{acmart}
\AtBeginDocument{%
  }

\copyrightyear{2027}
\acmYear{2027}
\setcopyright{cc}
\setcctype{by}
\acmConference[KDD '27]{Proceedings of the 33rd ACM SIGKDD Conference on Knowledge Discovery and Data Mining V.1}{August 01--05, 2027}{San Jose, CA, USA}
\acmBooktitle{Proceedings of the 33rd ACM SIGKDD Conference on Knowledge Discovery and Data Mining V.1 (KDD '27), August 01--05, 2027, San Jose, CA, USA}
\acmDOI{10.1145/3862868.3871200}
\acmISBN{979-8-4007-3134-1/2027/08}

\usepackage{booktabs}
\usepackage{graphicx}
\usepackage{colortbl}
\usepackage{multirow}
\usepackage{array}
\usepackage{tabularx,booktabs}
\newcolumntype{Y}{>{\centering\arraybackslash}X}
\usepackage{enumitem}
\newcommand{\proposed}{\textsf{TS-C3}}
\usepackage{xcolor}
\usepackage{pifont}
\newcommand{\cmark}{\textcolor{blue}{\ding{51}}}%
\newcommand{\xmark}{\textcolor{red}{\ding{55}}}%
\usepackage{bbding}
\usepackage{xcolor}
\usepackage{algorithm}
\usepackage{algpseudocode}
\usepackage{amsmath}
\usepackage{tabularx}
\usepackage{array}
\usepackage{xurl}      
\usepackage[table]{xcolor}

\newcolumntype{Y}{>{\raggedright\arraybackslash}X}

\usepackage{makecell}
\usepackage{cuted}
\usepackage{caption}

\begin{document}

\title{When Context Matters: Addressing Contextual Heterogeneity in Time Series Classification}

\author{Seungyoon Choi}
\authornote{Both authors contributed equally to this research.}
\affiliation{%
  \institution{KAIST}
  \city{Daejeon}
  \country{Republic of Korea}}
\email{csyoon08@kaist.ac.kr}

\author{Hyunchul Kim}
\authornotemark[1]
\affiliation{%
  \institution{KAIST}
  \city{Daejeon}
  \country{Republic of Korea}}
\email{khchul@kaist.ac.kr}

\author{Yerin Kim}
\affiliation{%
  \institution{SK hynix}
  \city{Icheon}
  \country{Republic of Korea}}
\email{yerin1.kim@sk.com}

\author{Sangheon Lee}
\affiliation{%
  \institution{SK hynix}
  \city{Icheon}
  \country{Republic of Korea}}
\email{sangheon0.lee@sk.com}

\author{Chanyoung Park}
\authornote{Corresponding author.}
\affiliation{%
  \institution{KAIST}
  \city{Daejeon}
  \country{Republic of Korea}}
\email{cy.park@kaist.ac.kr}
\renewcommand{\shortauthors}{Seungyoon Choi, Hyunchul Kim, Yerin Kim, Snagheon Lee, and Chanyoung Park}

\begin{abstract}
Time series classification aims to assign class labels to sequential data generated under diverse conditions and contexts. Existing methods often generate predictions based solely on time series signals, neglecting the categorical exogenous features that are commonly present in real-world scenarios. Recently, context-aware methods have been proposed that incorporate these exogenous features by jointly optimizing them with the downstream task. However, we identify two forms of heterogeneity induced by these categorical contexts—(1) decision boundary heterogeneity and (2) class distribution heterogeneity—both of which limit the effectiveness of such methods. Building on these insights, we propose \proposed, a novel framework that decouples the learning process into a context learning phase and a context-aware classification phase. This factorized design enables the model to effectively encode contextual semantics, empowering it to generate robust, group-specific classifications. Moreover, we introduce a context-guided augmentation strategy that alleviates class distribution discrepancies across different context groups. Extensive experiments on public benchmarks and a large-scale industrial dataset demonstrate the superiority of \proposed, demonstrating its effectiveness in leveraging categorical exogenous features for real-world time series classification. Our source code is available at~\url{https://github.com/seungyoon-Choi/TS-C3}.
\vspace{-1ex}
\end{abstract}
\vspace{-1ex}


\vspace{-1ex}
\vspace{-1ex}



\maketitle

\begin{figure}[t]
  \centering
  \includegraphics[width=0.95\linewidth]{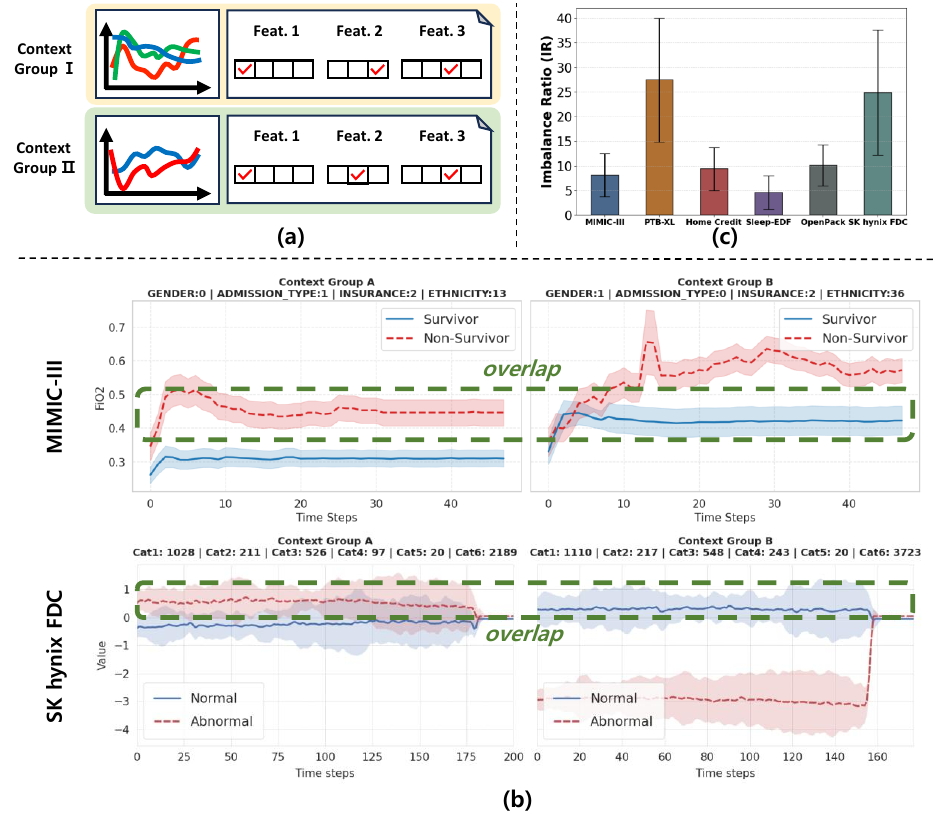}
  \vspace{-3.5ex}
  \caption{
  (a) Illustration of distinct context groups. (b) Comparison of class-conditional distributions between two distinct context groups in MIMIC-III and SK hynix FDC datasets. Solid and dashed lines depict the mean temporal patterns of distinct classes, with shaded areas denoting the variation within each class. (c) Average imbalance ratios (\# head samples / \# tail samples) of context groups across six datasets. Error bar: standard deviations.}
  \label{fig: motivation}
\vspace{-3ex}
\end{figure}
\vspace{-1ex}
\section{Introduction}
Time series classification (TSC) is a pivotal task in data science, as it serves as a core component of decision-making processes across a wide range of domains, including healthcare \cite{wang2024evaluate}, industry \cite{chen2023review}, and finance \cite{majumdar2020clustering}. Motivated by the representational capacity of deep neural networks, recent works \cite{cheng2023formertime, cheng2025convtimenet, zheng2014time} have increasingly adopted deep architectures for TSC, in which models learn discriminative representations by effectively capturing sequential patterns in time series data to predict predefined class labels.

Real-world time series datasets often extend beyond pure temporal signals, encompassing categorical exogenous features---such as physical conditions of patients in healthcare or operational settings in industrial applications---that provide essential context for the underlying time series \cite{johnson2016mimic, wagner2020ptb, home-credit-default-risk}. As illustrated in Figure~\ref{fig: motivation} (a), these features as a set define a unique \textit{context group}. Time series within the same context group share similar underlying properties, whereas time series from different groups can exhibit distinct characteristics. This variance underscores the practicality of treating samples from different context groups differently.
Consequently, recent approaches \cite{das2023long, chen2023tsmixer, wang2024timexer, cheng2024advancing} incorporate these categorical features to model the correlations and causalities between the exogenous context and temporal dynamics. To achieve this, these methods typically employ a joint framework, where the encoding of categorical context is optimized concurrently with the downstream task. 

However, we observed \textbf{decision boundary heterogeneity} in TSC, where exogenous features serve not only as correlating features but significantly shift the underlying time series distribution. Specifically, the distribution of temporal sequences for a specific class can diverge across context groups, causing similar patterns to be assigned different labels. 
For example, in healthcare, patients exhibiting similar sensor data may require different diagnoses depending on their physical profiles. 
This phenomenon is illustrated in Figure~\ref{fig: motivation} (b), where we analyze the class-conditional data distributions of two context groups in the MIMIC-III and SK hynix FDC datasets. Despite differing class labels, pronounced overlap of data distribution emerges across different context groups, e.g., the data distribution of non-survivor in Context Group A is similar to that of survivor in Context Group B in MIMIC-III. This heterogeneity results in a failure to fully utilize the exogenous features under the existing joint framework, as the model tends to learn a compromised global boundary rather than the distinct, context-dependent distributions required to generate group-specific predictions.

Furthermore, there exists \textbf{class distribution heterogeneity} that exacerbates the difficulty of context-aware classification. Class imbalance---characterized by the scarcity of samples in tail classes---has been widely recognized as a persistent challenge in classification tasks \cite{johnson2019survey, lin2017focal, kang2019decoupling}. This issue is often amplified in real-world TSC applications, where class distributions can vary markedly across different context groups. For instance, a fault-prone machine may yield a high proportion of anomalous sequences, while a robust machine may produce predominantly normal time series data. Figure~\ref{fig: motivation} (c) depicts the imbalance ratios across six datasets: the bars represent the average imbalance ratio, and the error bars indicate the standard deviations across context groups. The variance highlights substantial heterogeneity across different context groups. In such scenarios, conventional imbalance mitigation strategies (e.g., resampling \cite{wongvorachan2023comparison, zhao2022t}, cost-sensitive learning \cite{rezvani2023broad, lin2017focal}) relying on global class distributions can be inadequate, as they fail to represent the distinct imbalance ratios inherent to each context group. Thus, group-agnostic strategies can over- or under-emphasize the tail class depending on the context group. Conversely, relying solely on local statistics risks overlooking the underlying context of each group. To effectively overcome class distribution heterogeneity, the model must explicitly incorporate the intrinsic properties of each context group.

To address these limitations, we propose a novel
\textbf{T}ime \textbf{S}eries \textbf{C}lassifier with
\textbf{C}ategorical \textbf{C}ontext
(\textbf{\proposed}) that decouples contextual representation
learning from downstream classification. 
Specifically, \proposed~introduces a \textbf{context learning} phase that,
prior to classification, aligns categorical exogenous features with temporal
representations in a self-supervised manner. The temporal representation is
obtained from a backbone-agnostic encoder, for which we can employ either
off-the-shelf pretrained models \cite{goswami2024moment,ansari2024chronos,
woo2024unified,shi2024time} or domain-specific encoders trained through
self-supervised learning \cite{yue2022ts2vec,eldele2021time,nie2022time,
cheng2023timemae,zerveas2021transformer}. Inspired by prompt-based adaptation
to heterogeneous distributions \cite{wang2022s, kim2023one, choi2026compositional}, we encode the
categorical exogenous features into a \textit{contextual prompt} and align it
with the temporal representation of the corresponding series. The aligned
prompt thus summarizes the distributional characteristics of its context
group and supplies the classifier with an explicit group-specific conditioning
signal, thereby addressing \textit{decision-boundary heterogeneity}. Moreover,
since the alignment operates solely on the encoder output, the prompt can be
paired with any temporal encoder without backbone-specific architectural
modifications.

Moreover, we propose a context-guided augmentation strategy in the context learning process to mitigate the \textit{class distribution heterogeneity}. Here, the model utilizes the learned contextual prompts to generate context-specific samples, transferring semantic knowledge from exogenous features to the augmentation process rather than applying global, group-agnostic strategies. 
By explicitly capturing the latent distinctions between head and tail classes within each context group while simultaneously incorporating features from related context groups to facilitate cross-context knowledge transfer, the model synthesizes diverse, context-aware tail samples even within data-scarce context groups. Subsequently, the model executes a \textbf{context-aware classification} phase, optimizing the final classification task by fusing the pretrained temporal and contextual features. By integrating these complementary representations, our framework effectively captures group-specific dynamics, yielding robust classification performance. Extensive experiments on real-world datasets across diverse domains demonstrate the superiority of \textbf{\proposed}.

To summarize, our contributions are as follows:

\begin{itemize}
    \item We identify decision boundary heterogeneity and class distribution heterogeneity in time series classification datasets, demonstrating the necessity of decoupling the modeling of contextual information from the downstream classification.
    \item We propose \proposed, a framework utilizing a two-stage training strategy: (1) a context learning phase that encodes exogenous features via contextual prompts and utilizes them for context-guided augmentation to mitigate group-specific imbalance, and (2) a context-aware classification phase that generates robust predictions.
    
    \item Extensive experiments demonstrate that \proposed~outperforms existing baselines by effectively incorporating exogenous categorical features. Furthermore, we show that our framework allows for seamless integration with various time series encoders without modifying their architectures.
\end{itemize}
\section{Related Works}

\noindent{\textbf{Time Series Classification. }}
Time series classification (TSC) has attracted considerable research interest in recent years. Early deep learning approaches, including ResNet-based TSC models \cite{wang2017time} and InceptionTime \cite{ismail2020inceptiontime}, employed deep convolutional architectures to capture hierarchical and multi-scale temporal patterns. More recent advancements have been driven by architectures capable of modeling long-range temporal dependencies, such as Transformer-based models \cite{cheng2023formertime, liu2021gated}. To address the reliance on large labeled datasets in these supervised settings, subsequent research has shifted toward unsupervised and self-supervised representation learning. Methods like TS-TCC \cite{eldele2021time} and TS2Vec \cite{yue2022ts2vec} learn task-agnostic and shift-invariant representations, enabling effective downstream classification with reduced supervision. Most recently, the field has progressed toward foundation models, including MOMENT \cite{goswami2024moment}, Chronos \cite{ansari2024chronos}, and Time-MoE \cite{shi2024time}, which aim to learn universal representations for zero-shot and few-shot transfer across diverse tasks. However, these existing approaches predominantly focus on modeling internal temporal patterns, often overlooking auxiliary contextual information that is critical for fine-grained classification.

\smallskip
\noindent{\textbf{Time Series Analysis with Exogenous Information. }}
Incorporating exogenous information has been pivotal in enhancing the predictive capability of time series models. Early approaches often concatenated these features directly with temporal inputs, but recent advancements have introduced more sophisticated mechanisms to leverage such external signals. In the forecasting domain, TSMixer \cite{chen2023tsmixer} employs an all-MLP architecture to mix features across time and channel dimensions, while TiDE \cite{das2023long} utilizes an encoder-decoder framework where covariates are projected into a dense latent space. Similarly, TimeXer \cite{wang2024timexer} applies an endogenous-exogenous attention mechanism to adaptively select relevant external information. In the realm of classification, InstructTime \cite{cheng2024advancing} integrates multi-modal instructions to guide time series understanding.
Despite their innovations, these methods share a \textit{joint training paradigm} that conflates distinct context groups, limiting their effectiveness under decision boundary heterogeneity. Distinctively, \proposed~adopts a decoupled strategy, separating context learning from classification to explicitly model unique, group-specific distributional shifts.

\smallskip

\noindent{\textbf{Imbalanced Time Series Classification. }} Long-tailed class distributions in TSC bias models toward head classes, neglecting critical tail events \cite{cao2013integrated, moniz2016resampling}. To mitigate this, research has evolved into algorithmic cost-sensitive learning and data-level resampling. Cost-sensitive methods, such as Focal Loss \cite{lin2017focal} and Class-Balanced Loss \cite{cui2019class}, modify objectives to penalize misclassified tail samples. Alternatively, resampling strategies synthesize artificial tail data. While standard SMOTE \cite{chawla2002smote} relies on linear interpolation, advanced approaches employ deep generative models like TCGAN \cite{huang2023tcgan}, I-GAN \cite{pan2024improved}, and TimeVAE \cite{desai2111timevae} to better capture temporal dynamics. However, these methods predominantly address imbalance from a global perspective, ignoring the significant variation in class distributions across categorical context groups. Consequently, global penalties lack group-specific regularization, and standard resampling cannot guarantee uniform rebalancing within each context. In this work, we overcome these limitations via context-aware augmentation, which ensures unbiased learning by balancing data within each context group and leveraging cross-context knowledge transfer.

\section{Preliminaries}
\subsection{Problem Statement}

In the realm of time series classification with categorical exogenous features, let $\mathcal{D}_{train}=\{(\mathbf{x}_i, \mathbf{c}_i, y_i)\}_{i=1}^N$ denote a dataset comprising $N$ samples. Each instance consists of a time series sequence $\mathbf{x}_i\in\mathbb{R}^{T\times V}$ with sequence length $T$ and $V \geq 1$ variables,
paired with a tuple of $M$ categorical features $\mathbf{c}_i=(f_{i,1}, \dots, f_{i,M})$ that defines the instance's context group.
{Specifically, each element $f_{i,m}$ takes a value from a discrete space $\Omega_m$ associated with the $m$-th attribute, where $|\Omega_m|$ denotes the number of distinct categories for that feature level.}
We denote $\mathcal{C} = \{\mathbf{c}^1, \dots,\mathbf{c}^L \}$ as the set of all distinct context groups observed in the dataset.
The target $y_i\in\mathcal{Y}=\{y^1,\dots,y^K\}$ denotes the class label. Let $N^k$ denote the number of samples belonging to class $y^k$. We define the global class imbalance ratio (i.e., IR) as:
\begin{equation}
\small
    \mathrm{IR}
    =
    \frac{\max_{y^k\in\mathcal{Y}} N^k}
         {\min_{y^k\in\mathcal{Y}} N^k}.
\end{equation}
A larger value of $\mathrm{IR}$ indicates a greater disparity between the most and least frequent classes. The global head class is then defined as
$y^{head}=\mathrm{argmax}_{y^k\in\mathcal{Y}}N^k$.
We partition the remaining label space into a set of tail classes
$\mathcal{Y}^{tail}=\mathcal{Y}\setminus\{y^{head}\}$.
Given this formulation, our framework consists of a backbone time series encoder $E(\cdot)$ and a classifier $G(\cdot)$. The encoder maps the time series input to a latent representation $\mathbf{z} = E(\mathbf{x})$. Subsequently, the classifier predicts the target label $\hat{y} = G(\mathbf{c}, \mathbf{z})$ by incorporating the learned representation $\mathbf{z}$ with the categorical context $\mathbf{c}$. Our goal is to optimize these modules to ensure effective generalization across both the entire class spectrum and diverse categorical contexts.

\begin{figure*}[t]
  \centering
  \includegraphics[width=0.925\linewidth]{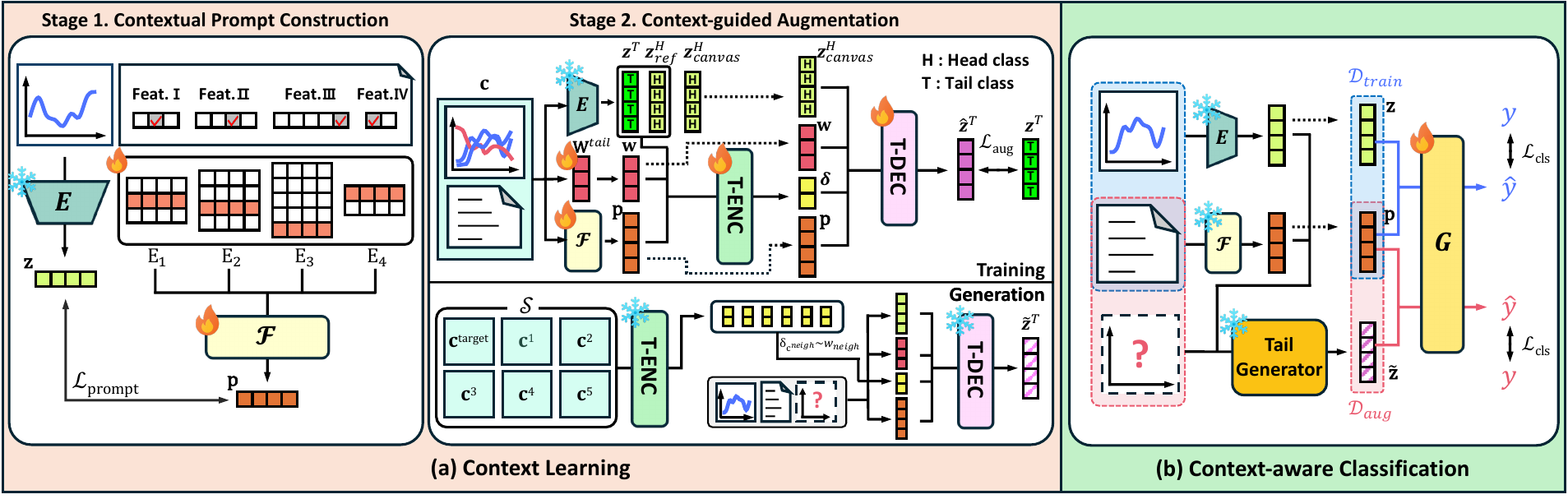}
  \vspace{-3ex}
  \caption{Overall framework of TS-C3. (a) Context Learning phase, consisting of Contextual Prompt Construction and Context-guided Augmentation stages. (b) Context-aware Classification phase.}
  \label{fig: main}
\vspace{-2.5ex}
\end{figure*}

\section{Proposed Method: \proposed}

In this section, we introduce the framework of \proposed, illustrated in Figure \ref{fig: main}. 
Our framework is structured into pretraining, context learning, and classification phases.
First, the temporal pre-training phase (Sec. \ref{sec: pretraining}) captures general sequential patterns. Second, the context learning phase comprises contextual prompt construction (Sec. \ref{sec: contextual_prompt}) and context-guided augmentation (Sec. \ref{sec: augmentation}). Finally, the context-aware classification phase (Sec. \ref{sec: classification}) generates robust predictions by integrating the learned representations.
\subsection{Pre-training Temporal Information}
\label{sec: pretraining}

In the initial phase, we extract latent representations, $\mathbf{z}_i = E(\mathbf{x}_i)$, using a backbone time series encoder. We adopt a backbone-agnostic approach, allowing us to either train a domain-specific encoder or leverage pre-trained foundation models to capture intrinsic temporal dynamics. During training, we omit label supervision and employ a self-supervised learning scheme to prevent the model from learning spurious correlations between temporal patterns and labels, which may vary depending on the contextual setting.

\subsection{Contextual Prompt Construction}
\label{sec: contextual_prompt}

While the pre-trained backbone extracts intrinsic temporal dynamics, relying solely on $\mathbf{z}$ is insufficient because decision boundaries often shift according to the underlying context (i.e., decision boundary heterogeneity). To adapt to these shifts, we introduce a contextual prompt construction module designed to generate a representative embedding, referred to as a \textit{contextual prompt}, which encapsulates the distributional characteristics of each context group.

\smallskip
\noindent{\textbf{Prompt Generation Mechanism. }}
For the $M$ categorical features, we initialize $M$ independent embedding matrices $\{\mathbf{E}_m\}_{m=1}^M$. Each $\mathbf{E}_m\in\mathbb{R}^{|\Omega_m|\times d}$ serves as a look-up table for the $m$-th feature type, mapping each discrete category into a dense vector in $\mathbb{R}^{d}$. Given a tuple $\mathbf{c}_i=(f_{i,1}, \dots, f_{i,M})$, we retrieve the corresponding embeddings $(\mathbf{e}_{i,1}, \dots,\mathbf{e}_{i,M})$. These vectors are then synthesized via a learnable MLP-based aggregation network $\mathcal{F}(\cdot)$ to produce the final contextual prompt $\mathbf{p}_i=\mathcal{F}(\textup{Concat}(\mathbf{e}_{i,1}, \dots,\mathbf{e}_{i,M}))\in\mathbb{R}^d$, which effectively serves as descriptor of $i$-th sample's categorical context.

\smallskip
\noindent{\textbf{Aligning Context with Temporal Dynamics.}}
We employ a self-supervised ranking objective to semantically align the generated prompt $\mathbf{p}_i$ with the temporal characteristics of its context group. Note that during this stage, the backbone encoder $E(\cdot)$ is frozen, and only the prompt construction module (i.e., $\{\mathbf{E}_m\}_{m=1}^M$ and $\mathcal{F}(\cdot)$) is updated. Specifically, treating the time series representation $\mathbf{z}_i$ as an anchor and its corresponding prompt $\mathbf{p}_i$ as the positive sample, we sample $R$ negative prompts $\{\bar{\mathbf{p}}_{i,r}\}_{r=1}^R$ from other instances within the mini-batch $\mathcal{B}$. The objective is to minimize the anchor-positive distance while enforcing a margin $\alpha$\footnote{We set the margin proportional to the embedding dimension, $\alpha=0.5\times\sqrt{d}$.} separation from negative pairs. The loss function $\mathcal{L}_\text{prompt}$ is formulated as:
\begin{equation}
\small
\label{eq: ranking_loss}
    \mathcal{L}_{\text{prompt}}=\frac{1}{|\mathcal{B}|}\sum_{\mathbf{x}_i\in\mathcal{B}}\sum_{r=1}^R\text{max}\Big(0, \alpha+\Vert\mathbf{z}_i-\mathbf{p}_i\Vert_2-\Vert\mathbf{z}_i-\bar{\mathbf{p}}_{i,r}\Vert_2\Big),
\end{equation}
where $\Vert\cdot\Vert_2$ represents the $L_2$ norm. Minimizing this objective compels the contextual prompt to reside in close proximity to the cluster of time series representations belonging to that specific context. Consequently, the learned prompt $\mathbf{p}_i$ essentially encodes a \textit{blueprint} of the data distribution specific to its context group.

\subsection{Context-guided Augmentation}
\label{sec: augmentation}

While the contextual prompts (i.e., $\mathbf{p}$) capture group-specific distributional characteristics, they do not inherently address the severe class imbalance that varies across context groups (i.e., class distribution heterogeneity). {Therefore, a rigorous augmentation strategy is needed to balance such variances.
A straightforward approach would be to generate synthetic samples based solely on the class-conditional distribution of existing tail instances within each context group. However, this is limited in some context groups as the extreme scarcity of tail samples distorts the inherent distribution.
To overcome this, we propose a context-guided augmentation strategy that leverages the relatively abundant head class samples as a seed for generation. The key insight is to capture the underlying relational structure within the context, specifically by learning the semantic \textit{difference} (or \textit{transformation}) required to map a head representation to a tail representation.} By modeling this relative transformation, we can generate high-fidelity representations of tail classes by projecting the representations of abundant head samples onto the distinct semantic regions occupied by tail classes. To achieve this goal, we introduce the context-aware tail generator, a core component specifically designed to generate context-specific tail instances.

\subsubsection{Context-aware Tail Generator}

For a context group $\mathbf{c}^l$ characterized by its prompt
$\mathbf{p}^l$, the generator learns a latent transition from the
head-class distribution to the distribution of a target tail class
$y_k\in\mathcal{Y}^{\mathrm{tail}}$.
\smallskip

\noindent\textbf{Transition Encoder.}
Within the context group $\mathbf{c}^l$, we sample a pair of time
series sequences $(\mathbf{x}_i^H,\mathbf{x}_j^{T_k})$ from the
head class $y^{\mathrm{head}}$ and the target tail class $y_k$,
respectively. Their temporal representations are obtained as
$\mathbf{z}_i^H=E(\mathbf{x}_i^H)$ and
$\mathbf{z}_j^{T_k}=E(\mathbf{x}_j^{T_k})$. The transition encoder
infers a latent transition vector
$\boldsymbol{\delta}_{\mathbf{c}^l,y_k}\in\mathbb{R}^{d_t}$
conditioned on the context prompt and target tail class:
\begin{equation}
\vspace{-0.5ex}
\small
\boldsymbol{\delta}_{\mathbf{c}^l,y_k}
=
\mathrm{T\!-\!ENC}
\left(
\mathbf{p}^l,
\mathbf{w}_{y_k},
\mathbf{z}_i^H,
\mathbf{z}_j^{T_k}
\right).
\vspace{-1ex}
\end{equation}
Here, $\mathbf{w}_{y_k}\in\mathbb{R}^{d_e}$ is retrieved from the
learnable tail-class embedding matrix
$\mathbf{W}_{\mathrm{tail}}
\in\mathbb{R}^{|\mathcal{Y}^{\mathrm{tail}}|\times d_e}$ and
specifies the target tail class. The resulting
$\boldsymbol{\delta}_{\mathbf{c}^l,y_k}$ represents the
context- and class-conditioned semantic shift required to transform
a head representation toward the target tail distribution within
$\mathbf{c}^l$.

\noindent\textbf{Transition Decoder.}
The transition decoder applies the inferred semantic shift to the
head representation while conditioning on the same context and
target class:
\begin{equation}
\vspace{-1ex}
\small
\hat{\mathbf{z}}_j^{T_k}
=
\mathrm{T\!-\!DEC}
\left(
\mathbf{p}^l,
\mathbf{w}_{y_k},
\mathbf{z}_i^H,
\boldsymbol{\delta}_{\mathbf{c}^l,y_k}
\right),
\vspace{-1ex}
\end{equation}
where $\hat{\mathbf{z}}_j^{T_k}$ denotes the generated representation
of the target tail class $y_k$. Conditioning the decoder on
$\mathbf{p}^l$ and $\mathbf{w}_{y_k}$ guides the generated
representation toward the distribution associated with the specified
context and tail class.

\subsubsection{Training the Tail Generator}

{To train the tail generator effectively, we use a cross-injection strategy with a balanced sampling protocol.
Let $\mathcal{D}^{\mathbf{c}^l}_{head}=\{\mathbf{x}_i^H\}_{i=1}^{N^{head}_l}$ and $\mathcal{D}_{tail}^{\mathbf{c}^l, y^k}=\{\mathbf{x}_j^{T_k}\}_{j=1}^{N^k_l}$ denote the sets of instances for the head class and a tail class $y^k$ within the context group $\mathbf{c}^l$, respectively. To balance the class frequencies, we pair each head sample $\mathbf{x}_i^H$ with a randomly selected tail instance $\mathbf{x}_j^{T_k}$ from $\mathcal{D}_{tail}^{\mathbf{c}^l, y^k}$ with replacement, creating a balanced training set.
We then apply a cross-injection mechanism to decouple the dual roles of the head sample as both a \textit{reference} for the directional semantic shift calculation and a \textit{canvas} for generation. For the training batch $\{\mathbf{x}_i^H\}_{i=1}^{N_l^{head}}$, we randomly permute the indices to obtain a shuffled set $\{\mathbf{x}_{\sigma(i)}^H\}_{i=1}^{N_l^{head}}$. For each pair, $\mathbf{x}_{ref}^H = \mathbf{x}_i^H$ serves as the reference, and $\mathbf{x}_{canvas}^H = \mathbf{x}_{\sigma(i)}^H$ as the canvas. This stochastic shuffling ensures that $\mathbf{x}_{canvas}^H \neq \mathbf{x}_{ref}^H$ with high probability, forcing the network to learn a generalized semantic shift $\delta_{\mathbf{c}^l, y^k}$ transferable across instances. To summarize, our cross-injected augmentation process is formally expressed as:}
\vspace{-1ex}
\begin{equation}
\label{eq: transition_generation}
\begin{split}
    \delta_{\mathbf{c}^l, y^k} &= \text{T-ENC}(\mathbf{p}^l, \mathbf{w}_{y^k}, \mathbf{z}_{ref}^H, \mathbf{z}_{j}^{T_k}), \\
    \hat{\mathbf{z}}_j^{T_k} &= \text{T-DEC}(\mathbf{p}^l, \mathbf{w}_{y^k}, \mathbf{z}_{canvas}^H, \delta_{\mathbf{c}^l, y^k}).
\end{split}
\end{equation}
\noindent Here, $\mathbf{z}_{ref}^H = E(\mathbf{x}_{ref}^H)$ and $\mathbf{z}_{j}^{T_k} = E(\mathbf{x}_j^{T_k})$ respectively denote the representations of the reference head and the sampled tail instance used to infer the semantic shift. Similarly, $\mathbf{z}_{canvas}^H = E(\mathbf{x}_{canvas}^H)$ represents the representation of the shuffled head sample, acting as the base canvas for generation. The augmentation framework is optimized via the cosine distance loss to maximize the semantic alignment between the ground-truth tail representation $\mathbf{z}_j^{T_k}$ and the synthesized representation $\hat{\mathbf{z}}_j^{T_k}$:

\vspace{-1ex}
\begin{equation}
\small
\label{eq: training_encoder_decoder}
    \mathcal{L}_{\text{aug}} = 1 - \frac{\mathbf{z}_j^{T_k} \cdot \hat{\mathbf{z}}_j^{T_k}}{\|\mathbf{z}_j^{T_k}\|_2 \|\hat{\mathbf{z}}_j^{T_k}\|_2}.
\end{equation}

\noindent Here, we jointly train the tail generator, class embeddings $\mathbf{w}_{y_k}$ and contextual prompts $\mathbf{p}^l$. Consequently, the role of $\mathbf{p}^l$ evolves from merely summarizing data distributions (in Sec.~\ref{sec: contextual_prompt}) to encoding the causal dynamics governing the class boundaries within the context.

\subsubsection{Context-guided Generation via Knowledge Transfer}
\label{sec: cross-context knowledge transfer}
Once the tail generator is trained, we generate synthetic tail
representations to mitigate class-distribution heterogeneity.
Since intra-group generation can be unreliable when tail samples
are scarce, we introduce a \textit{cross-context knowledge transfer}
strategy and construct the candidate source set
$\mathcal{S}=\{\mathbf{c}^{target}\}\cup\{\mathbf{c}^{src}|\text{sim}(\mathbf{p}^{target}, \mathbf{p}^{src})>\tau\}$.
Here, $\operatorname{sim}(\cdot,\cdot)$ denotes cosine similarity,
and $\tau$ is adaptively determined from the distribution of pairwise
prompt similarities. Within $\mathcal{S}$, candidate contexts are
sampled according to their prompt similarities with the target
context. The detailed adaptive thresholding and sampling procedure
is provided in Appendix~\ref{app:adaptive_source_selection}.
Subsequently, we sample a context group
$\mathbf{c}^{neigh}\in\mathcal{S}$ and derive the transition vector
$\delta_{\mathbf{c}^{neigh},y^k}$ from a random head--tail pair
$(\mathbf{z}_{neigh}^{H},\mathbf{z}_{neigh}^{T_k})$ drawn from
$\mathbf{c}^{neigh}$, while conditioning the inference on the source
prompt $\mathbf{p}^{neigh}$:

\vspace{-1.5ex}
\begin{equation}
\label{eq: delta_generate}
\small
    \delta_{\mathbf{c}^{neigh}, y^k}=\text{T-ENC}(\mathbf{p}^{neigh}, \mathbf{w}_{y^k}, \mathbf{z}_{neigh}^H, \mathbf{z}_{neigh}^{T_k}).
\end{equation}

\noindent Then, the decoder synthesizes the tail representation by applying $\delta_{\mathbf{c}^{neigh}, y^k}$ to a target canvas $\mathbf{z}_{target}^H$ drawn from the context $\mathbf{c}^{target}$, while conditioning on $\mathbf{p}^{target}$ to rigorously enforce the target distributional constraints:
\begin{equation}
\label{eq: tail_generate}
\small
    \tilde{\mathbf{z}}^{T_k}=\text{T-DEC}(\mathbf{p}^{target}, \mathbf{w}_{y^k}, \mathbf{z}_{target}^{H}, \delta_{\mathbf{c}^{neigh},y^k}).
\end{equation}
\noindent We execute this generation procedure for every tail class (i.e., $\forall_{y^k\in\mathcal{Y}_{tail}}$) across all context groups (i.e., $\forall _{\mathbf{c}^l\in\mathcal{C}}$) until the tail class cardinality reaches parity with the context-specific head class frequency, and aggregate the resulting synthetic samples to form the final augmented dataset $\mathcal{D}_{aug}$. Formally, this dataset is constructed as the union of synthetic sample representations across all contexts and tail classes: $\mathcal{D}_{aug} = \bigcup_{\mathbf{c}^l \in \mathcal{C}} \bigcup_{y^k \in \mathcal{Y}_{tail}} \{(\tilde{\mathbf{z}}^{T_k}, \mathbf{c}^l, y^k)\}$ \footnote{Note that $\mathcal{D}_{aug}$ comprises latent representations $\mathbf{z}$ rather than raw time series $\mathbf{x}$, as our generation process operates entirely within the latent feature space.}. This compilation enriches the intra-class diversity by borrowing variations from semantically related contexts while strictly preserving the distributional characteristics of the target domain.


\subsection{Context-aware Classification}
\label{sec: classification}
In the final phase of our framework, we train a classifier to perform the downstream task using the enriched data distribution. We first construct a comprehensive training set $\mathcal{D}_{{train}^{+}}$ by uniting the original dataset $\mathcal{D}_{train}$ and the synthetically augmented dataset $\mathcal{D}_{aug}$ generated in the previous step (i.e., $\mathcal{D}_{train^{+}} = \mathcal{D}_{train} \cup \mathcal{D}_{aug}$).

\smallskip
\noindent{\textbf{Classifier Design.}}
The classifier $G(\cdot)$ is designed to leverage both the intrinsic temporal dynamics and the categorical context. For each instance $\mathbf{x}_i$, the input to the classifier is the concatenation of the time series representation $\mathbf{z}^{+}_i$ and the contextual prompt $\mathbf{p}_i$:
\begin{equation}
\small
\label{eq: classification}
    \hat{y}_i = G([ \mathbf{p}_i \parallel \mathbf{z}^{+}_i]), \quad \text{where} \quad \mathbf{z}^{+}_i= \begin{cases} 
       \mathbf{z}_{i} & \text{if} \ \mathbf{x}_i\in \mathcal{D}_{train} \\
       \tilde{\mathbf{z}}_{i} & \text{otherwise} 
    \end{cases}
\end{equation}
where $\parallel$ denotes the concatenation operation, and $\hat{\mathbf{y}}_i$ represents the predicted class probability distribution obtained via the Softmax function. By combining the contextual prompt with the temporal representation
at the classifier input, \proposed~supports backbone-agnostic
integration without modifying the temporal encoder architecture. Note that during this phase, we exclusively optimize the classifier $G(\cdot)$ while keeping all other modules frozen. This allows the model to learn a context-aware decision boundary on a stable feature space.

\smallskip
\noindent{\textbf{Optimization Objective.}}
To optimize the classifier, we employ the cross-entropy Loss. Given that the class imbalance has been explicitly mitigated through our context-guided augmentation strategy, we compute the objective over the augmented training set $\mathcal{D}_{train^+}$ without additional re-weighting factors:
\begin{equation}
\small
\label{eq: classification_loss}
\mathcal{L}_{\text{cls}} = -\frac{1}{|\mathcal{D}_{train^+}|} \sum_{i=1}^{|\mathcal{D}_{train^+}|} \sum_{c=1}^{K} y_{i,c} \log(\hat{y}_{i,c}),
\end{equation}
where $K$ denotes the total number of classes, and $y_{i,c}$ is a binary indicator that equals 1 if class $c$ is the correct label for sample $i$, and 0 otherwise. $\hat{y}_{i,c}$ represents the predicted probability for class $c$. Minimizing $\mathcal{L}_\text{cls}$ on the enriched dataset establishes robust and contextually adaptive decision boundaries.

\begin{table*}[t]
\centering
\caption{Performance comparison on the MIMIC-III, PTB-XL, Home Credit, Sleep-EDF, OpenPack, and SK hynix FDC datasets, averaged over five random seeds. The upper sections list baseline methods, while the lower sections show \proposed~integrated with different time series backbones. Gray-shaded rows indicate the results of \proposed, with relative changes over each backbone shown in parentheses. Metrics include Accuracy, F1-score, AUROC, and AUPRC. The best and second-best results are bolded and underlined, respectively. The last row reports average relative gains over the two backbone integrations. Additional results are provided in Appendix~\ref{app: full table}.}
\label{tab: main}
\vspace{-2.75ex}

\providecommand{\stackval}[2]{}
\renewcommand{\stackval}[2]{%
    \begin{tabular}{@{}c@{}}
        #1\\
        \scriptsize{(#2)}
    \end{tabular}%
}

\resizebox{\textwidth}{!}{%
\begin{tabular}{lcccccccccccccccccccccccc}
\toprule
\multirow{2}{*}{\textbf{Method}}
& \multicolumn{4}{c}{\textbf{MIMIC-III}}
& \multicolumn{4}{c}{\textbf{PTB-XL}}
& \multicolumn{4}{c}{\textbf{Home Credit}}
& \multicolumn{4}{c}{\textbf{Sleep-EDF}}
& \multicolumn{4}{c}{\textbf{OpenPack}}
& \multicolumn{4}{c}{\textbf{SK hynix FDC}} \\
\cmidrule(lr){2-5}
\cmidrule(lr){6-9}
\cmidrule(lr){10-13}
\cmidrule(lr){14-17}
\cmidrule(lr){18-21}
\cmidrule(lr){22-25}

& \textbf{Acc} & \textbf{F1} & \textbf{AUROC} & \textbf{AUPRC}
& \textbf{Acc} & \textbf{F1} & \textbf{AUROC} & \textbf{AUPRC}
& \textbf{Acc} & \textbf{F1} & \textbf{AUROC} & \textbf{AUPRC}
& \textbf{Acc} & \textbf{F1} & \textbf{AUROC} & \textbf{AUPRC}
& \textbf{Acc} & \textbf{F1} & \textbf{AUROC} & \textbf{AUPRC}
& \textbf{Acc} & \textbf{F1} & \textbf{AUROC} & \textbf{AUPRC} \\
\midrule

\rowcolor{blue!8}
\multicolumn{25}{l}{\textbf{Time Series Classification Model}} \\
\addlinespace

ResNet
& 0.8783 & 0.7129 & 0.8264 & 0.7295
& 0.6507 & 0.5328 & 0.8628 & 0.5923
& \underline{0.8994} & 0.5135 & 0.5747 & 0.5166
& 0.7407 & 0.6769 & 0.8786 & 0.6590
& 0.4377 & 0.4260 & 0.7486 & 0.4055
& 0.9562 & 0.6592 & 0.8464 & 0.6608 \\

InceptionTime
& 0.8947 & 0.7343 & 0.8487 & 0.7715
& \underline{0.6728} & 0.5634 & 0.8733 & 0.6167
& 0.8879 & 0.5178 & 0.5761 & 0.5164
& 0.7567 & 0.6933 & 0.9085 & 0.7067
& 0.5657 & 0.5846 & 0.8163 & 0.6099
& 0.9633 & 0.7121 & 0.8846 & 0.7277 \\

MiniRocket
& 0.8282 & 0.6791 & 0.8144 & 0.7196
& 0.6491 & 0.5438 & 0.8426 & 0.5541
& 0.8571 & 0.5136 & 0.5431 & 0.5103
& 0.7443 & 0.6700 & 0.8727 & 0.6576
& 0.5802 & 0.6049 & 0.8019 & 0.6129
& 0.9450 & 0.6284 & 0.7650 & 0.5975 \\

ModernTCN
& 0.8908 & 0.7291 & 0.8392 & 0.7440
& 0.5027 & 0.3357 & 0.6941 & 0.3515
& 0.8939 & 0.5153 & 0.5479 & 0.5106
& 0.7350 & 0.6715 & 0.8792 & 0.6380
& 0.5383 & 0.5741 & 0.7804 & 0.5764
& 0.9552 & 0.6831 & 0.8538 & 0.6835 \\

\midrule
\rowcolor{blue!8}
\multicolumn{25}{l}{\textbf{Context-aware Baseline}} \\
\addlinespace

TiDE
& 0.8786 & 0.6853 & 0.7441 & 0.6544
& 0.3159 & 0.2118 & 0.5119 & 0.2060
& 0.8702 & 0.5059 & 0.5132 & 0.5027
& 0.2745 & 0.2275 & 0.5304 & 0.2179
& 0.3006 & 0.3021 & 0.6725 & 0.2278
& 0.9309 & 0.5348 & 0.5341 & 0.5114 \\

TSMixer
& 0.8837 & 0.7253 & 0.8489 & 0.7278
& 0.4603 & 0.2561 & 0.6311 & 0.2903
& \textbf{0.9322} & 0.4825 & 0.4905 & 0.4993
& 0.6067 & 0.4965 & 0.8096 & 0.4950
& 0.3254 & 0.2996 & 0.7874 & 0.3979
& 0.9595 & 0.4897 & 0.5012 & 0.5002 \\

TimeXer
& \underline{0.8988} & 0.7462 & 0.8716 & 0.7927
& 0.5617 & 0.4176 & 0.7660 & 0.4375
& 0.8930 & 0.5148 & 0.5963 & 0.5216
& 0.7355 & 0.6636 & 0.9039 & 0.6918
& 0.5915 & 0.6260 & 0.8967 & 0.6960
& 0.9623 & 0.7463 & 0.8949 & 0.7597 \\

InstructTime
& 0.8794 & 0.3769 & - & -
& 0.6022 & 0.4950 & - & -
& \textbf{0.9322} & 0.4825 & - & -
& 0.5227 & 0.3491 & - & -
& 0.3204 & 0.2686 & - & -
& \underline{0.9701} & 0.7535 & - & - \\

\midrule
\rowcolor{blue!8}
\multicolumn{25}{l}{\textbf{Domain-specific Encoder}} \\
\addlinespace

TS-TCC
& 0.8948 & 0.5799 & 0.8090 & 0.5533
& 0.6471 & 0.5079 & 0.7949 & 0.5079
& 0.8133 & 0.4328 & 0.5401 & 0.4311
& 0.6601 & 0.6016 & 0.8767 & 0.6320
& 0.6452 & 0.6532 & 0.9079 & 0.7215
& 0.9528 & 0.5066 & 0.7296 & 0.4438 \\

\rowcolor{gray!15}
TS-TCC + \proposed
& \stackval{\textbf{0.9103}}{+1.7\%}
& \stackval{\textbf{0.8131}}{+40.2\%}
& \stackval{\textbf{0.9053}}{+11.9\%}
& \stackval{\textbf{0.8915}}{+61.1\%}
& \stackval{\textbf{0.6925}}{+7.0\%}
& \stackval{\textbf{0.6674}}{+31.4\%}
& \stackval{\textbf{0.9033}}{+13.6\%}
& \stackval{\textbf{0.6772}}{+33.3\%}
& \stackval{0.8427}{+3.6\%}
& \stackval{\underline{0.6637}}{+53.4\%}
& \stackval{\textbf{0.8183}}{+51.5\%}
& \stackval{\textbf{0.6948}}{+61.2\%}
& \stackval{\textbf{0.8539}}{+29.4\%}
& \stackval{\textbf{0.8038}}{+33.6\%}
& \stackval{\textbf{0.9697}}{+10.6\%}
& \stackval{\textbf{0.8125}}{+28.6\%}
& \stackval{\underline{0.7030}}{+9.0\%}
& \stackval{\textbf{0.7678}}{+17.5\%}
& \stackval{\textbf{0.9302}}{+2.5\%}
& \stackval{\textbf{0.8107}}{+12.4\%}
& \stackval{\textbf{0.9717}}{+2.0\%}
& \stackval{\textbf{0.8225}}{+62.4\%}
& \stackval{\textbf{0.9689}}{+32.8\%}
& \stackval{\underline{0.8737}}{+96.9\%} \\

\midrule
\rowcolor{blue!8}
\multicolumn{25}{l}{\textbf{Time Series Foundation Model}} \\
\addlinespace

Moirai
& 0.8738 & 0.5027 & 0.7885 & 0.4683
& 0.4939 & 0.4038 & 0.7488 & 0.4331
& 0.8195 & 0.4541 & 0.6059 & 0.4129
& 0.6381 & 0.5884 & 0.8429 & 0.5937
& 0.6902 & 0.6567 & 0.8947 & 0.7231
& 0.9546 & 0.5072 & 0.8035 & 0.4635 \\

\rowcolor{gray!15}
Moirai + \proposed
& \stackval{0.8838}{+1.1\%}
& \stackval{\underline{0.7939}}{+57.9\%}
& \stackval{\underline{0.8838}}{+12.1\%}
& \stackval{\underline{0.8647}}{+84.6\%}
& \stackval{0.6253}{+26.6\%}
& \stackval{\underline{0.6038}}{+49.5\%}
& \stackval{\underline{0.8782}}{+17.3\%}
& \stackval{\underline{0.6702}}{+54.7\%}
& \stackval{0.8425}{+2.8\%}
& \stackval{\textbf{0.6770}}{+49.1\%}
& \stackval{\underline{0.8149}}{+34.5\%}
& \stackval{\underline{0.6881}}{+66.7\%}
& \stackval{\underline{0.8329}}{+30.5\%}
& \stackval{\underline{0.7849}}{+33.4\%}
& \stackval{\underline{0.9355}}{+11.0\%}
& \stackval{\underline{0.7970}}{+34.2\%}
& \stackval{\textbf{0.7388}}{+7.0\%}
& \stackval{\underline{0.7631}}{+16.2\%}
& \stackval{\underline{0.9295}}{+3.9\%}
& \stackval{\underline{0.8029}}{+11.0\%}
& \stackval{0.9558}{+0.1\%}
& \stackval{\underline{0.8119}}{+60.1\%}
& \stackval{\underline{0.9497}}{+18.2\%}
& \stackval{\textbf{0.8835}}{+90.6\%} \\

\midrule
\textbf{Avg. gain}
& +1.4\% & +49.1\% & +12.0\% & +72.9\%
& +16.8\% & +40.5\% & +15.5\% & +44.0\%
& +3.2\% & +51.2\% & +43.0\% & +63.9\%
& +29.9\% & +33.5\% & +10.8\% & +31.4\%
& +8.0\% & +16.9\% & +3.2\% & +11.7\%
& +1.1\% & +61.2\% & +25.5\% & +93.7\% \\

\bottomrule
\end{tabular}%
}
\vspace{-2.5ex}
\end{table*}

\subsection{Overall Training Pipeline}
The pipeline of \proposed~adopts a decoupled strategy to address
decision-boundary and class-distribution heterogeneity. It first
extracts temporal representations using a backbone encoder
(Sec.~\ref{sec: pretraining}), then learns contextual prompts for
group-specific distributions and performs context-guided
augmentation through cross-context knowledge transfer
(Secs.~\ref{sec: contextual_prompt} and
\ref{sec: augmentation}). Finally, the classifier is optimized on the
enriched dataset using the learned contextual prompts, while the
remaining modules are kept frozen
(Sec.~\ref{sec: classification}). Algorithm~\ref{alg: pseudo}
summarizes the overall procedure.

\section{Experiments}

\noindent\textbf{Datasets. }
As this study represents the first attempt to address decision boundary and class distribution heterogeneities prevalent in time series classification within a practical framework, selecting appropriate benchmarks is critical. Therefore, we utilize datasets that satisfy three essential criteria: (1) available ground-truth class labels, (2) rich categorical features, and (3) class imbalance. To this end, we employ five public datasets spanning the healthcare (i.e., \textbf{MIMIC-III} \cite{johnson2016mimic}, \textbf{PTB-XL} \cite{wagner2020ptb}, \textbf{Sleep-EDF} \cite{kemp2000analysis}), finance (i.e., \textbf{Home Credit} \cite{home-credit-default-risk}), and industrial activity recognition (i.e., \textbf{OpenPack} \cite{yoshimura2024openpack}) domains, alongside one proprietary dataset from the industrial domain (i.e., \textbf{SK hynix FDC}). Detailed dataset statistics and the corresponding exogenous contextual features are provided in Appendix \ref{app: dade}.

\smallskip
\noindent\textbf{Baselines. }
To ascertain the efficacy and adaptability of \proposed, we evaluate it against a diverse array of competitive methods categorized into three distinct groups. First, we compare our framework with representative time series classification models that do not explicitly leverage exogenous contextual features \footnote{Appendix~\ref{app:context_augmented_tsc} additionally reports results obtained by integrating contextual information into these time series classification baselines.}. This category includes widely used convolutional and kernel-based classifiers, namely \textbf{ResNet} \cite{wang2017time}, \textbf{InceptionTime} \cite{ismail2020inceptiontime}, and \textbf{MiniRocket} \cite{dempster2021minirocket}, as well as a recent strong temporal convolutional architecture, \textbf{ModernTCN} \cite{luo2024moderntcn}. Second, we compare our framework against exogenous-aware baselines capable of explicitly integrating auxiliary features. This category includes advanced architectures originally tailored for handling covariates in forecasting tasks—specifically \textbf{TSMixer} \cite{chen2023tsmixer}, \textbf{TiDE} \cite{das2023long}, and \textbf{TimeXer} \cite{wang2024timexer}—as well as the recent multi-modal time series classification framework, \textbf{InstructTime} \cite{cheng2024advancing}.\footnote{For all baselines with standard classification objectives, we use Focal Loss to address class imbalance. For InstructTime, which uses an autoregressive objective, we instead apply class weights to its loss.} Third, to demonstrate the backbone-agnostic versatility of our approach, we apply \proposed~atop a wide spectrum of backbone time series encoders (i.e., $E(\cdot)$ in Sec.~\ref{sec: pretraining}). We employ representative unsupervised representation learning models, including \textbf{TS2Vec} \cite{yue2022ts2vec}, \textbf{TST} \cite{zerveas2021transformer}, \textbf{PatchTST} \cite{nie2022time}, \textbf{TimeMAE} \cite{cheng2023timemae}, and \textbf{TS-TCC} \cite{eldele2021time}. Furthermore, we extend our evaluation to time series foundation models, specifically \textbf{MOMENT} \cite{goswami2024moment}, \textbf{Chronos} \cite{ansari2024chronos}, \textbf{Moirai} \cite{woo2024unified}, and \textbf{TimeMoE} \cite{shi2024time}, to verify the compatibility of our framework with large-scale pre-trained networks. 

\vspace{-1ex}

\smallskip
\noindent\textbf{Evaluation Metrics. }
To comprehensively assess the model's performance, particularly given the long-tailed nature of the datasets, we employ four standard evaluation metrics: \textbf{Accuracy}, \textbf{F1-score}, \textbf{AUROC}, and \textbf{AUPRC}. While Accuracy serves as a fundamental measure of overall correctness, it can be biased toward head classes in imbalanced scenarios. Therefore, we prioritize metrics that offer a more nuanced view of the model's ability to distinguish tail classes. 
We report the macro-averaged F1-score, obtained by averaging the class-wise harmonic means of precision and recall, which gives equal importance to each class and penalizes poor performance on tail classes.
We further report macro-averaged AUROC and AUPRC, computed by evaluating each class in a one-vs-rest manner and then averaging the class-wise scores. AUROC evaluates discriminative performance across classification thresholds, whereas AUPRC is particularly informative under severe class imbalance because it reflects the precision–recall trade-off for each class.
Please refer to Appendix~\ref{app: implementation_details} for implementation details.

\vspace{-1.5ex}
\subsection{Overall Performance}
\label{sec: observation}
\vspace{-0.5ex}
The experimental results comparing \proposed~with various baselines across six datasets are summarized in Table~\ref{tab: main}.\footnote{For InstructTime, AUROC and AUPRC are omitted due to its text generation framework, which produces discrete labels instead of continuous probabilistic scores.} We make the following key observations:
\textbf{(1)} \proposed~exhibits strong backbone-agnostic adaptability. It can be readily combined with self-supervised representation learning methods (i.e., TS-TCC), as well as the foundation model (i.e., Moirai), consistently improving performance across all datasets and evaluation metrics.
These results demonstrate that \proposed~is capable of utilizing representations from diverse backbone encoders to operate agnostically, enabling classification that is dynamically adapted to heterogeneous contexts. Moreover, the substantial improvements observed in F1-score and AUPRC under class-imbalanced settings demonstrate that \proposed~effectively supports balanced classification by generating context-specific tail representations. 
\textbf{(2)} \proposed~also consistently outperforms time series classification models. This indicates that improving temporal representation learning alone is insufficient when the class-conditional patterns and label distributions vary across contexts. By explicitly incorporating contextual information, \proposed~enables context-dependent classification beyond what can be achieved by context-agnostic time series encoders.
\textbf{(3)} \proposed~substantially outperforms exogenous-aware baselines (i.e., TiDE, TSMixer, TimeXer, and InstructTime), particularly in F1-score, AUROC, and AUPRC. This suggests that treating exogenous features merely as auxiliary inputs is insufficient to capture context-dependent decision boundaries and heterogeneous class distributions. In contrast, \proposed~learns contextual prompts separately from downstream classification and employs context-guided augmentation to improve robustness under group-specific imbalance.

\begin{table}[t]
    \centering
    \setlength{\tabcolsep}{2pt}
    \caption{Ablation study on MIMIC-III, PTB-XL, Home Credit, and SK hynix FDC. F1-score, AUROC (AUC), and AUPRC (AUP) are reported to evaluate the impact of contextual prompt (i.e., $\mathbf{p}$) and context-guided augmentation (i.e., \textit{CgA}).}
    \label{tab: ablation}
    \vspace{-2ex}
    \resizebox{1.0\columnwidth}{!}{
    \begin{tabular}{c|c|c|ccc|ccc|ccc|ccc}
        \toprule
        \multirow{2}{*}{\textbf{Row}}
        & \multicolumn{2}{c|}{\textbf{Component}}
        & \multicolumn{3}{c|}{\textbf{MIMIC-III}}
        & \multicolumn{3}{c|}{\textbf{PTB-XL}}
        & \multicolumn{3}{c|}{\textbf{Home Credit}}
        & \multicolumn{3}{c}{\textbf{SK hynix FDC}} \\
        \cmidrule(lr){2-3}
        \cmidrule(lr){4-6}
        \cmidrule(lr){7-9}
        \cmidrule(lr){10-12}
        \cmidrule(lr){13-15}
        & \textbf{$\mathbf{p}$} & \textbf{\textit{CgA}}
        & \textbf{F1} & \textbf{AUC} & \textbf{AUP}
        & \textbf{F1} & \textbf{AUC} & \textbf{AUP}
        & \textbf{F1} & \textbf{AUC} & \textbf{AUP}
        & \textbf{F1} & \textbf{AUC} & \textbf{AUP} \\
        \midrule

        (1) & \xmark & \xmark
        & 0.580 & 0.809 & 0.553
        & 0.508 & 0.795 & 0.508
        & 0.433 & 0.540 & 0.431
        & 0.507 & 0.730 & 0.444 \\
        \midrule

        (2)-1 & \small \textit{OneHot} & \xmark
        & 0.641 & 0.819 & 0.664
        & 0.527 & 0.806 & 0.512
        & 0.515 & 0.596 & 0.495
        & 0.597 & 0.798 & 0.631 \\

        (2)-2 & \small \textit{Joint} & \xmark
        & 0.703 & 0.821 & 0.798
        & 0.541 & 0.816 & 0.511
        & 0.555 & 0.704 & 0.576
        & 0.664 & 0.841 & 0.744 \\

        (2)-3 & \cmark & \xmark
        & 0.758 & 0.879 & 0.827
        & 0.575 & 0.843 & 0.552
        & 0.601 & 0.762 & 0.631
        & 0.710 & 0.860 & 0.753 \\
        \midrule

        (3)-1 & \multirow{12}{*}{\cmark} & \small \textit{Focal}
        & 0.759 & 0.883 & 0.825
        & 0.576 & 0.853 & 0.598
        & 0.622 & 0.753 & 0.645
        & 0.737 & 0.879 & 0.783 \\

        (3)-2 & & \small \textit{Jitt.}
        & 0.763 & 0.888 & 0.832
        & 0.581 & 0.820 & 0.598
        & 0.633 & 0.762 & 0.662
        & 0.731 & 0.848 & 0.774 \\

        (3)-3 & & \small \textit{Perm.}
        & 0.761 & 0.873 & 0.798
        & 0.576 & 0.823 & 0.591
        & 0.604 & 0.758 & 0.632
        & 0.707 & 0.831 & 0.749 \\

        (3)-4 & & \small T-SMOTE
        & 0.753 & 0.877 & 0.816
        & 0.544 & 0.824 & 0.575
        & 0.599 & 0.733 & 0.639
        & 0.740 & 0.882 & 0.772 \\

        (3)-5 & & \small TCGAN
        & 0.766 & 0.891 & 0.828
        & 0.579 & 0.833 & 0.606
        & 0.639 & 0.771 & 0.681
        & 0.747 & 0.889 & 0.791 \\

        (3)-6 & & \small I-GAN
        & 0.721 & 0.841 & 0.796
        & 0.571 & 0.836 & 0.608
        & 0.589 & 0.721 & 0.619
        & 0.724 & 0.876 & 0.763 \\

        (3)-7 & & \small TimeVAE
        & 0.749 & 0.873 & 0.837
        & 0.589 & 0.845 & 0.619
        & 0.615 & 0.725 & 0.641
        & 0.745 & 0.878 & 0.799 \\

        (3)-8 & & \small w/o \textit{KT}
        & 0.776 & 0.903 & 0.848
        & 0.621 & 0.848 & 0.627
        & 0.649 & 0.768 & 0.675
        & 0.765 & 0.907 & 0.823 \\

        (3)-9 & & \small \cmark~(\textit{random})
        & 0.737 & 0.846 & 0.773
        & 0.584 & 0.756 & 0.529
        & 0.538 & 0.704 & 0.498
        & 0.728 & 0.800 & 0.749 \\

        (3)-10 & & \small \cmark~(\textit{direct copy})
        & 0.759 & 0.876 & 0.789
        & 0.604 & 0.827 & 0.629
        & 0.638 & 0.734 & 0.629
        & 0.733 & 0.868 & 0.810 \\

        (3)-11 & & \small \cmark~(\textit{mixup})
        & 0.764 & 0.868 & 0.796
        & 0.609 & 0.837 & 0.630
        & 0.639 & 0.747 & 0.644
        & 0.760 & 0.872 & 0.814 \\

        (3)-12 & & \cmark
        & \textbf{0.813} & \textbf{0.905} & \textbf{0.892}
        & \textbf{0.667} & \textbf{0.903} & \textbf{0.677}
        & \textbf{0.664} & \textbf{0.818} & \textbf{0.695}
        & \textbf{0.823} & \textbf{0.969} & \textbf{0.874} \\
        \bottomrule
    \end{tabular}
    }
    \vspace{-4ex}
\end{table}
\vspace{-2ex}

\subsection{Ablation Study}
\vspace{-0.5ex}
To comprehensively evaluate the impact of the contextual prompt (i.e., $\mathbf{p}$) and context-guided augmentation (i.e., \textit{CgA}) modules in \proposed\footnote{We consistently utilized TS-TCC as the default backbone time series encoder throughout the ablation studies and the further analysis in Sec.~\ref{sec: further_analysis}.}, we conduct ablation studies in Table~\ref{tab: ablation}. Experiments are conducted over 16 cases, with performance reported for each.

\vspace{-1.5ex}

\subsubsection{Effectiveness of Contextual Prompt}

To validate the effectiveness of contextual prompting in \proposed, we compare the case that utilizes the contextual prompt (Row (2)–3) with the case without contextual prompts (Row (1)) and two alternative cases for incorporating exogenous features (Rows (2)–1\&2). These alternative cases include directly injecting one-hot–encoded exogenous features into the classifier (i.e., \textbf{\textit{OneHot}}) and adopting an end-to-end joint learning framework in which the prompt construction module and the classifier are optimized together (i.e., \textbf{\textit{Joint}}).
We have the following observations: \textbf{(1)} Incorporating exogenous features via any encoding scheme leads to significant improvements across all metrics compared to the baseline utilizing no exogenous features (Row (1) vs. (2)). This validates the fundamental benefits of incorporating auxiliary context information, which enriches the input representation and thereby enhances overall classification performance.
\textbf{(2)} \proposed's contextual prompting consistently outperforms other encoding approaches (Row (2)-1\&2 vs. (2)-3). Specifically, one-hot encoding fails to capture intrinsic relationships between categorical features, thereby precluding positive knowledge transfer across similar contexts. Furthermore, both alternative cases optimize context learning and the downstream task within a joint framework. Consequently, they tend to learn a global boundary rather than context group-specific boundaries, failing to adequately address decision boundary heterogeneity. 
\textbf{(3)} The gains from incorporating exogenous features are larger on MIMIC-III, Home Credit, and SK hynix FDC than on PTB-XL. These datasets contain a greater variety of categorical features and context groups, indicating stronger decision boundary heterogeneity and thus a greater need for effective contextual encoding.

\vspace{-1.25ex}

\subsubsection{Effectiveness of Context-guided Augmentation}
To validate the effectiveness of context-guided augmentation in
\proposed, we compare twelve configurations for addressing class
imbalance (Rows (3)-1\textasciitilde12). These include group-agnostic
strategies, namely Focal Loss (\textbf{\textit{Focal}}), Jittering
(\textbf{\textit{Jitt.}}), Permutation (\textbf{\textit{Perm.}}),
\textbf{TCGAN} \cite{huang2023tcgan}, \textbf{I-GAN}
\cite{pan2024improved}, and \textbf{TimeVAE}
\cite{desai2111timevae}, as well as group-specific strategies,
including \textbf{T-SMOTE} \cite{zhao2022t}, \proposed~without
cross-context knowledge transfer (\textbf{w/o \textit{KT}}), and
three alternative transfer rules based on random selection, direct
copying, and mixup.\footnote{Context groups are inherited from the
source samples for Jittering, Permutation, and TimeVAE. They are
randomly assigned for TCGAN and I-GAN and preserved during
intra-group interpolation for T-SMOTE.} Row (3)-12 corresponds to
the complete context-guided augmentation strategy of \proposed.
We make the following observations:
\textbf{(1)} Group-agnostic strategies do not consistently improve
over the prompt-only configuration in Row (2)-3. Since they apply
the same rebalancing or generation rule across all contexts, they
fail to account for heterogeneous class distributions and may
over- or under-emphasize tail classes depending on the context
group.
\textbf{(2)} Removing cross-context knowledge transfer leads to
consistent performance degradation (Row (3)-8 vs. Row (3)-12).
This indicates that relying only on intra-group samples is
insufficient when tail observations are scarce within individual
contexts.
\textbf{(3)} The alternative transfer rules based on random
selection, copying, and mixup also underperform the complete method
(Rows (3)-9\textasciitilde11 vs. Row (3)-12). This demonstrates that the
benefit of cross-context transfer does not arise merely from reusing
information from other groups. Selecting source contexts with similar prompts and adapting their tail representations to the target context are both important.
\textbf{(4)} Overall, the complete context-guided augmentation
strategy achieves the strongest performance across all datasets and
metrics. By conditioning tail representation generation on both
contextual prompts and class information, \proposed~better preserves
the group-specific characteristics of minority classes.
\textbf{(5)} The gains from context-guided augmentation are
relatively larger on datasets with more severe class imbalance, such
as PTB-XL and SK hynix FDC. This trend indicates that the proposed
augmentation strategy becomes particularly beneficial when tail
samples are scarce and the degree of imbalance varies substantially
across context groups.

\vspace{-1.5ex}
\subsection{Further Analysis}
\label{sec: further_analysis}

\begin{figure}[t]
  \centering
  \includegraphics[width=0.875\linewidth]{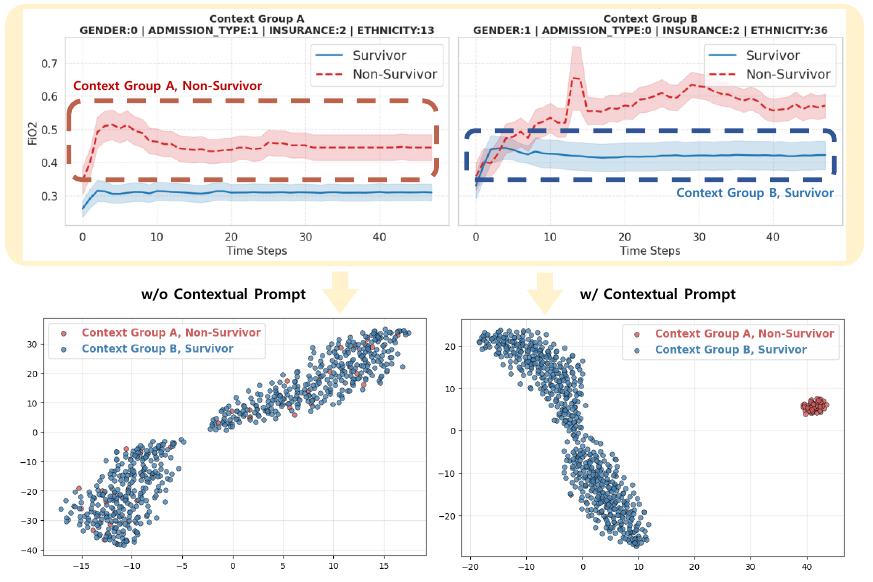}
  \vspace{-3ex}
  \caption{
  t-SNE visualization of representations for similar time series under differing context groups in the MIMIC-III dataset: (Left) without contextual prompts vs. (Right) with contextual prompts.}
  \label{fig: visualize}
\vspace{-3ex}
\end{figure}
\vspace{-0.25ex}
\subsubsection{Qualitative Analysis of Contextual Prompt}

To investigate whether the contextual prompts in \proposed~effectively distinguish between similar time series with distinct contexts, Figure~\ref{fig: visualize}~presents t-SNE visualizations of representations on the MIMIC-III dataset, comparing cases with and without the contextual prompts. 
The upper section illustrates the class-conditional distributions across context groups A and B for the MIMIC-III dataset, consistent with the context groups defined in Figure~\ref{fig: motivation} (b). We focused on two distinct subsets (i.e., \textbf{Context Group A, Non-Survivor} vs. \textbf{Context Group B, Survivor}) that exhibit similar time series distributions but are assigned different class labels due to their divergent context groups. The lower section visualizes the representations of the two subsets under two conditions: with (i.e., $\mathbf{p}\parallel\mathbf{z}$) and without (i.e., only $\mathbf{z}$) contextual prompts. While representations overlap in the same space without contextual prompts due to similar time series distributions (\textit{left part}), the inclusion of contextual prompts clearly segregates them by context group (\textit{right part}), enabling \proposed~to resolve decision boundary heterogeneity. Further quantitative evidence showing that the learned contextual prompts capture the underlying time-series distributions is provided in Appendix~\ref{app:similarity_validation}.

\begin{table}[t]
    \centering
    \caption{Quantitative evaluation of generated sample quality using MMD (Lower is better). The best results are bolded.}
    \label{tab: mmd_results}
    \vspace{-2ex}
    \resizebox{0.85\columnwidth}{!}{
    \begin{tabular}{lccccccc}
        \toprule
        \textbf{Dataset} & Jittering & Permutation & TCGAN & I-GAN & TimeVAE & T-SMOTE & \proposed \\
        \midrule
        MIMIC-III & 0.753 & 0.811 & 0.903 & 0.673 & 0.799 & 0.698 & \textbf{0.537} \\
        PTB-XL    & 0.525 & 0.644 & 0.767 & 0.329 & 0.649 & 0.417 & \textbf{0.231} \\
        \bottomrule
    \end{tabular}
    }
\vspace{-3ex}
\end{table}

\begin{figure}[t]
  \centering
  \includegraphics[width=0.925\linewidth]{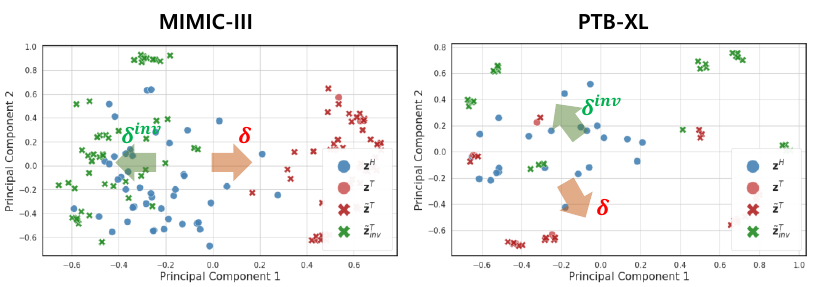}
  \vspace{-3ex}
  \caption{
  PCA visualization of synthetic representations generated using $\delta$ (i.e., $\tilde{\mathbf{z}}^T$) and $\delta^{inv}$ (i.e., $\tilde{\mathbf{z}}_{inv}^T$).}
  \label{fig: delta}
\vspace{-5ex}
\end{figure}

\vspace{-1.5ex}

\subsubsection{Quality of Context-guided Augmentation}

To validate the quality of the data generated by \proposed's context-guided augmentation module, we compare our strategy with other augmentation strategies. Table~\ref{tab: mmd_results}~presents the Maximum Mean Discrepancy (MMD) results on the MIMIC-III and PTB-XL datasets. Here, the MMD is calculated using a multi-bandwidth RBF kernel to measure the distributional difference between generated and real tail representations within each context group, and then averaged the resulting values across context groups. Our strategy achieves the best MMD score, demonstrating that our context-guided augmentation strategy faithfully approximates the distinct data distributions of each context group. To further assess whether the transition vector $\delta$ effectively captures the semantic shift from head to tail representations, Figure~\ref{fig: delta} presents PCA visualizations of the latent space for the MIMIC-III and PTB-XL datasets. We plot four distinct categories of representations within a specific context group: real head (i.e., $\mathbf{z}^H$), real tail (i.e., $\mathbf{z}^T$), synthetic tail generated using the original $\delta$ (i.e., $\tilde{\mathbf{z}}^T$), and \textit{inverse} synthetic tail generated using the negated vector $\delta^{inv}=-\delta$ (i.e., $\tilde{\mathbf{z}}^T_{inv}$). Specifically, $\tilde{\mathbf{z}}^T_{inv}$ is obtained by feeding the negated transition vector $\delta^{inv}$ into the tail generator (i.e., Eq.~\ref{eq: tail_generate}) while keeping the $\mathbf{p}$, $\mathbf{w}$, and $\mathbf{z}^H$ identical to the original generation process. As illustrated, the \textit{inverse} synthetic tail samples are projected in the opposite direction from the head cluster relative to the tail class. This result serves as strong evidence that $\delta$ correctly encodes the vector directionality necessary for the semantic transformation from head to tail.

\vspace{-1.5ex}

\begin{table}[t]
    \centering
    \caption{
    Group-wise F1-score comparison before and after applying
    \proposed~under different levels of decision-boundary and
    class-distribution heterogeneity. Groups A--D represent
    increasing levels of heterogeneity.
    }
    \label{tab:groupwise_heterogeneity}
    \vspace{-1.5ex}
    \providecommand{\groupresult}[3]{}
    \renewcommand{\groupresult}[3]{%
        \begin{tabular}{@{}c@{}}
            #1 $\rightarrow$ #2\\[-0.3ex]
            \scriptsize $(+#3)$
        \end{tabular}%
    }

    \resizebox{0.9\columnwidth}{!}{%
    \begin{tabular}{lcccc}
        \toprule
        \textbf{Dataset}
        & \textbf{Group A}
        & \textbf{Group B}
        & \textbf{Group C}
        & \textbf{Group D} \\
        \midrule

        \multicolumn{5}{c}{
            \textbf{Decision-Boundary Heterogeneity}
        } \\
        \midrule

        MIMIC-III
        & \groupresult{0.673}{0.834}{0.160}
        & \groupresult{0.613}{0.831}{0.219}
        & \groupresult{0.523}{0.810}{0.287}
        & \groupresult{0.443}{0.793}{0.350} \\

        PTB-XL
        & \groupresult{0.583}{0.682}{0.100}
        & \groupresult{0.563}{0.683}{0.120}
        & \groupresult{0.473}{0.633}{0.160}
        & \groupresult{0.443}{0.608}{0.165} \\

        Home Credit
        & \groupresult{0.524}{0.683}{0.159}
        & \groupresult{0.458}{0.667}{0.209}
        & \groupresult{0.319}{0.638}{0.319}
        & \groupresult{0.247}{0.619}{0.372} \\

        Sleep-EDF
        & \groupresult{0.764}{0.818}{0.054}
        & \groupresult{0.704}{0.809}{0.105}
        & \groupresult{0.538}{0.784}{0.246}
        & \groupresult{0.475}{0.730}{0.256} \\

        OpenPack
        & \groupresult{0.728}{0.777}{0.049}
        & \groupresult{0.683}{0.774}{0.091}
        & \groupresult{0.613}{0.735}{0.121}
        & \groupresult{0.592}{0.723}{0.131} \\

        SK hynix FDC
        & \groupresult{0.753}{0.843}{0.089}
        & \groupresult{0.639}{0.821}{0.182}
        & \groupresult{0.462}{0.774}{0.312}
        & \groupresult{0.224}{0.754}{0.530} \\

        \addlinespace
        \textbf{Avg. $\Delta$F1}
        & \textbf{0.102}
        & \textbf{0.154}
        & \textbf{0.241}
        & \textbf{0.301} \\

        \midrule

        \multicolumn{5}{c}{
            \textbf{Class-Distribution Heterogeneity}
        } \\
        \midrule

        MIMIC-III
        & \groupresult{0.664}{0.853}{0.189}
        & \groupresult{0.624}{0.833}{0.209}
        & \groupresult{0.584}{0.811}{0.227}
        & \groupresult{0.503}{0.788}{0.286} \\

        PTB-XL
        & \groupresult{0.562}{0.683}{0.122}
        & \groupresult{0.538}{0.693}{0.156}
        & \groupresult{0.485}{0.647}{0.163}
        & \groupresult{0.475}{0.623}{0.148} \\

        Home Credit
        & \groupresult{0.487}{0.683}{0.196}
        & \groupresult{0.451}{0.663}{0.212}
        & \groupresult{0.320}{0.638}{0.318}
        & \groupresult{0.269}{0.631}{0.362} \\

        Sleep-EDF
        & \groupresult{0.724}{0.823}{0.099}
        & \groupresult{0.680}{0.810}{0.129}
        & \groupresult{0.573}{0.794}{0.221}
        & \groupresult{0.513}{0.755}{0.242} \\

        OpenPack
        & \groupresult{0.704}{0.783}{0.079}
        & \groupresult{0.662}{0.773}{0.111}
        & \groupresult{0.624}{0.724}{0.100}
        & \groupresult{0.609}{0.722}{0.113} \\

        SK hynix FDC
        & \groupresult{0.728}{0.835}{0.107}
        & \groupresult{0.649}{0.826}{0.177}
        & \groupresult{0.458}{0.784}{0.326}
        & \groupresult{0.328}{0.752}{0.424} \\

        \addlinespace
        \textbf{Avg. $\Delta$F1}
        & \textbf{0.132}
        & \textbf{0.166}
        & \textbf{0.226}
        & \textbf{0.262} \\

        \bottomrule
        \vspace{-1ex}
    \end{tabular}%
    }
\vspace{-5ex}
\end{table}

\subsubsection{Performance across Different Levels of Context Heterogeneity}

We further investigate whether the improvements achieved by
\proposed~are consistently observed across context groups with
different levels of heterogeneity. For each dataset, context groups
are independently ranked according to their decision-boundary and
class-distribution heterogeneity scores and divided into four groups. Group A contains contexts with the lowest
heterogeneity, whereas Group D contains those with the highest.
The heterogeneity scores are computed using the training split, and
group-wise F1-scores are evaluated on the test split. Detailed definitions of the two heterogeneity measures
are provided in Appendix~\ref{app:heterogeneity_measurement}.
As shown in the upper panel of
Table~\ref{tab:groupwise_heterogeneity}, \proposed~improves the
F1-score across all datasets and all levels of decision-boundary
heterogeneity. Baseline performance generally decreases as
heterogeneity increases, whereas the gains from \proposed~become
progressively larger for groups with greater heterogeneity. This trend
supports the role of contextual prompts in capturing
context-specific class geometry and enabling context-dependent
classification.
The lower panel shows that \proposed~also yields positive gains
across all levels of class-distribution heterogeneity. The average
gain generally becomes larger toward the higher-heterogeneity groups,
indicating that context-guided augmentation becomes increasingly
beneficial as class distributions differ more substantially across
contexts. Overall, the improvements are not concentrated in a
limited subset of context groups and are particularly pronounced
under greater heterogeneity.


\begin{table}[t]
    \centering
    \caption{
    Comparison of per-epoch training runtime in seconds across six
datasets. The upper block reports the runtime of model training,
while the lower block compares the runtime of augmentation
strategies.
    }
    \vspace{-2.5ex}
    \label{tab: time_efficiency}

    \renewcommand{\arraystretch}{1.1}
    \setlength{\tabcolsep}{4pt}
    \aboverulesep=0ex
    \belowrulesep=0ex

    \resizebox{\columnwidth}{!}{%
        \begin{tabular}{lcccccc}
            \toprule
            \textbf{Method}
            & \textbf{MIMIC-III}
            & \textbf{PTB-XL}
            & \textbf{Home Credit}
            & \textbf{Sleep-EDF}
            & \textbf{OpenPack}
            & \textbf{SK hynix FDC} \\
            \midrule

            \rowcolor[gray]{0.9}
            \multicolumn{7}{l}{
                \textbf{Model Training}
            } \\
            \midrule

            ResNet
            & 7.8
            & 2.5
            & 6.7
            & 36.2
            & 2.4
            & 118.2 \\

            InceptionTime
            & 69.3
            & 19.4
            & 57.4
            & 281.1
            & 19.3
            & 967.7 \\

            MiniRocket
            & 43.0
            & 11.7
            & 21.6
            & 137.7
            & 10.5
            & 354.9 \\

            ModernTCN
            & 48.8
            & 10.0
            & 10.8
            & 62.7
            & 5.5
            & 189.9 \\

            TiDE
            & 4.12
            & 1.77
            & 2.98
            & 28.6
            & 2.1
            & 42.26 \\

            TSMixer
            & 3.48
            & 1.59
            & 2.67
            & 24.8
            & 1.8
            & 36.77 \\

            TimeXer
            & 32.67
            & 8.39
            & 5.63
            & 61.1
            & 5.2
            & 95.24 \\

            InstructTime
            & 141.41
            & 46.69
            & 131.25
            & 625.6
            & 49.9
            & 2158.51 \\

            \proposed
            & 38.21
            & 8.50
            & 9.69
            & 56.22
            & 5.3
            & 147.81 \\

            \midrule

            \rowcolor[gray]{0.9}
            \multicolumn{7}{l}{
                \textbf{Augmentation}
            } \\
            \midrule

            TCGAN
            & 36.21
            & 15.83
            & 37.22
            & 88.76
            & 28.46
            & 229.37 \\

            I-GAN
            & 782.47
            & 427.34
            & 831.44
            & 1833.21
            & 763.8
            & 4879.31 \\

            TimeVAE
            & 28.14
            & 13.18
            & 29.96
            & 62.79
            & 25.38
            & 179.42 \\

            T-SMOTE
            & 1.96
            & 0.82
            & 1.11
            & 2.31
            & 2.03
            & 6.27 \\

            \proposed
            & 21.51
            & 6.47
            & 17.86
            & 59.33
            & 19.26
            & 125.14 \\

            \bottomrule
        \end{tabular}%
    }
\vspace{-4.5ex}
\end{table}

\subsubsection{Training Runtime}
\label{sec:training_runtime}

Table~\ref{tab: time_efficiency} compares the per-epoch training
runtime of \proposed~and its counterparts for two key components:
model training and augmentation. All methods are evaluated with a
batch size of 64. For \proposed, model training includes the time
required to optimize both the contextual prompt and the
classifier.\footnote{Measured as the total time required to optimize
the contextual prompt in Eq.~\ref{eq: ranking_loss} and the
classifier in Eq.~\ref{eq: classification_loss}.} Augmentation
runtime corresponds to the optimization of the context-guided tail
generator.\footnote{Measured as the time required to optimize the
tail generator in Eq.~\ref{eq: training_encoder_decoder}.}
Regarding model training, \proposed~decouples contextual
representation learning from downstream classification to address
decision-boundary heterogeneity. Despite involving two sequential
optimization stages, its runtime remains within approximately
$1.7\times$ that of TimeXer and is about 45--85\% lower than that of
InceptionTime across the evaluated datasets. This computational
efficiency is also maintained on the large-scale Sleep-EDF and
SK hynix FDC datasets, demonstrating that the additional optimization
stage introduces manageable overhead as the dataset scale increases.
For augmentation, the context-guided augmentation module of
\proposed~is consistently more efficient than the generative
strategies TCGAN, I-GAN, and TimeVAE across all six datasets.
Although T-SMOTE is faster due to its simple interpolation-based
procedure, it performs only intra-group interpolation and does not
support cross-context knowledge transfer. As shown in
Table~\ref{tab: ablation}, T-SMOTE therefore remains less effective
than the complete context-guided augmentation strategy. Overall,
\proposed~achieves strong predictive performance while maintaining
manageable training costs for both model optimization and
context-guided augmentation.

\begin{figure}[t]
  \centering
  \includegraphics[width=0.95\linewidth]{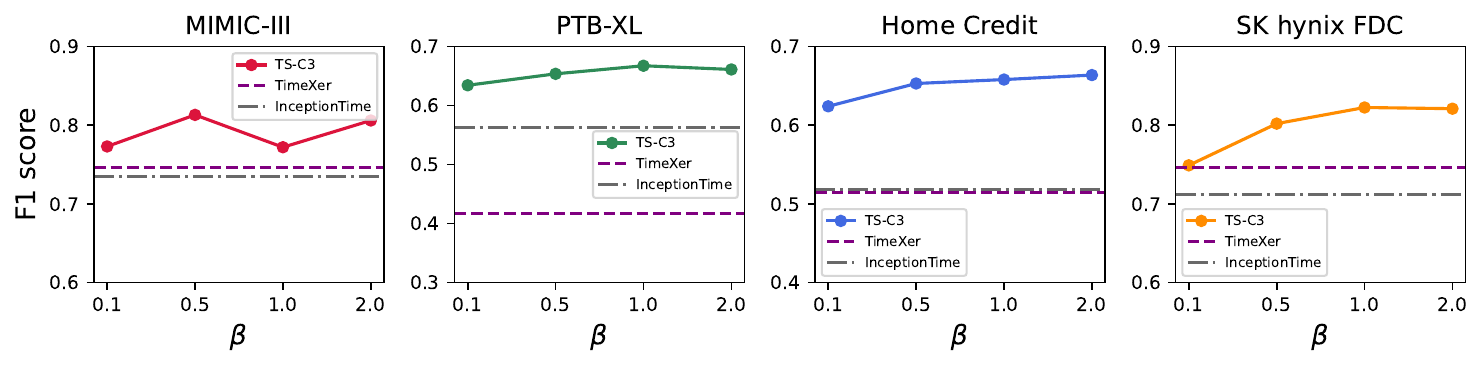}
  \vspace{-3.5ex}
  \caption{
  Parameter sensitivity analysis of $\beta$.}
  \label{fig: sensitivity}
\vspace{-5ex}
\end{figure}

\vspace{-1ex}
\subsubsection{Parameter Sensitivity}
\label{sec:parameter_sensitivity}
In Figure~\ref{fig: sensitivity}, we analyze the sensitivity of
\proposed~to $\beta$, which controls the adaptive threshold $\tau$
for cross-context knowledge transfer in
Section~\ref{sec: cross-context knowledge transfer}. We compare its
F1-score with those of the strongest baselines, TimeXer and
InceptionTime, on MIMIC-III, PTB-XL, Home Credit, and SK hynix FDC.
Across all tested values of $\beta$, \proposed~consistently
outperforms both baselines on all four datasets while maintaining
relatively stable performance. These results demonstrate that the
adaptive thresholding scheme enables robust cross-context transfer
without high sensitivity to the choice of $\beta$. A very small
value of $\beta$ tends to yield relatively lower performance on
most datasets, as the resulting permissive threshold may introduce
knowledge from less relevant context groups.


\section{Conclusion}

In this work, we investigate the importance of leveraging categorical exogenous features in the realm of time series classification. We identify two forms of heterogeneity (decision boundary heterogeneity and class distribution heterogeneity) that hinder the application of existing jointly optimized approaches. Building on these insights, we propose \proposed, a novel framework that decouples the modeling of contextual information from downstream classification to generate robust, context-aware predictions. Specifically, \proposed~employs a context learning phase, comprising contextual prompt construction and context-guided augmentation, to explicitly encode the underlying properties of diverse context groups. Subsequently, it executes a context-aware classification phase, where the model predicts class labels by utilizing both the temporal and contextual features of the input. Through extensive experiments and ablation studies on public benchmarks and a large-scale industrial dataset, we demonstrate the effectiveness of \proposed~in leveraging categorical exogenous features for real-world time series classification.

\section*{Acknowledgements.}
This work was supported by the National IT Industry Promotion Agency (NIPA) grant funded by the Korean government (MSIT) (AI-Based Dark Factory Design and Integration Solution, No. RS-2026-25621604) and the National Research Foundation of Korea (NRF) grant funded by the Ministry of Science and ICT (RS-2022-NR068758), which provided research funding and infrastructure support. This research was supported by SK hynix AICC (K25.03) through research funding and technical contributions.

\clearpage


\bibliographystyle{ACM-Reference-Format}
\bibliography{sample-base}

\appendix

\section{Dataset Details}\label{app: dade}
We detail the exogenous features utilized for context-aware time series classification across each dataset. While we incorporate the complete set of available features for the five public benchmarks, the exogenous features for the proprietary industrial benchmark were carefully selected based on their domain relevance.
\begin{itemize}[leftmargin=0.5cm]
\item \textbf{MIMIC-III} includes five categorical features that represent patient demographics and administrative details alongside physiological time series. These features are \textit{gender}, \textit{admission type} (e.g., emergency, elective), \textit{insurance type}, \textit{ethnicity}, and \textit{marital status}. These attributes provide critical context for distinguishing the varying levels of medical risk associated with each patient.
\item \textbf{PTB-XL} provides three static attributes for each ECG recording: \textit{sex}, recording \textit{site}, and \textit{age category}. Specifically, the continuous age variable is discretized into 5-year intervals to form the \textit{age category}, serving as a key demographic indicator that influences cardiac signal patterns.
\item \textbf{Home Credit} incorporates a rich set of eight categorical features reflecting the applicant's socioeconomic status. These include \textit{loan type} (e.g., cash loans, revolving loans), \textit{gender}, \textit{car ownership}, \textit{real estate ownership}, \textit{income type}, \textit{education level}, \textit{marital status}, and \textit{housing type}. These features collectively define the borrower's profile, which is essential for assessing credit default risk.
\item \textbf{Sleep-EDF} includes five categorical features that capture subject-level and recording-level information for sleep stage classification. These features are \textit{age category}, \textit{sex}, \textit{study type}, \textit{night index}, and \textit{study condition}. In particular, demographic attributes such as age and sex provide subject-specific context, while recording-related attributes help characterize variations across sleep studies and acquisition conditions.
\item \textbf{OpenPack} incorporates six categorical features describing user attributes and task-specific conditions in wearable activity recognition. These features include \textit{scenario}, \textit{subject age category}, \textit{sex}, \textit{dominant hand}, \textit{experience group}, and \textit{item count group}. These attributes provide contextual information about both the participant and the activity setting, which is important for distinguishing fine-grained operational actions from wearable sensor signals.
\item \textbf{SK hynix FDC} is an industrial dataset collected from a semiconductor manufacturing process, where Fault Detection and Classification (FDC) is used to monitor equipment conditions and identify operational abnormalities. The dataset includes six equipment-related categorical features\footnote{The specific feature definitions are not disclosed due to confidentiality restrictions.}, which provide contextual information for distinguishing normal and abnormal operating conditions.

\end{itemize}

\begin{table}[h]
\centering
\caption{Descriptive statistics of the datasets.}
\renewcommand{\arraystretch}{1.1}
    \resizebox{0.95\linewidth}{!}{
    \begin{tabular}{l c c c c c c}
    \toprule
     Dataset & MIMIC-III & PTB-XL & Home Credit & Sleep-EDF & OpenPack & SK hynix FDC \\ \midrule \midrule
     Imbalance Ratio (IR) & 8.14 & 27.46 & 9.40 & 4.6 & 10.15 & 24.86 \\ \midrule 
     \# Data & 40,348 & 7,466 & 69,524 & 237,950 & 14,375 & 831,333 \\ \midrule 
     Sequence Length & 48 & 500 & 21 - 192 & 500 & 31 - 512 & 20 - 500 \\ \midrule 
     \# Categories & 5 & 3 & 8 & 5 & 6 & 6 \\ \midrule 
     \# Context Groups & 1,231 & 458 & 1,857 & 36 & 66 & 23,794 \\ \midrule 
     \# Variables & 17 & 12 & 1 & 3 & 6 & 1 \\ \midrule
     \# Classes & 2 & 5 & 2 & 5 & 10 & 2 \\ \bottomrule 
    \end{tabular}}
\label{tab: data_statistics}
\end{table}

\noindent Detailed statistics are summarized in Table~\ref{tab: data_statistics}. We apply dataset-specific preprocessing procedures to construct the
temporal inputs, categorical contexts, and classification labels used
in our experiments. Detailed preprocessing instructions and the
corresponding scripts for all datasets are provided in the
\texttt{preprocessing/} directory of our
\href{https://github.com/seungyoon-Choi/TS-C3}
{code repository}.

\section{Adaptive Source-Context Selection}
\label{app:adaptive_source_selection}

For a target context $\mathbf{c}^{target}$, candidate source contexts
are selected using an adaptive threshold derived from the distribution
of pairwise prompt similarities. Specifically, the threshold is
defined as
\begin{equation}
\tau
=
\mu_{\mathrm{sim}}
+
\beta\sigma_{\mathrm{sim}},
\end{equation}
where $\mu_{\mathrm{sim}}$ and $\sigma_{\mathrm{sim}}$ denote the
mean and standard deviation of pairwise cosine similarities between
contextual prompts, respectively. The hyperparameter $\beta$ controls
the selectivity of the candidate source set. A larger value retains
fewer and more similar contexts, whereas a smaller value allows a
broader set of source contexts.

For each candidate context
$\mathbf{c}^{neigh}\in\mathcal{S}$, we assign the normalized sampling
probability
\begin{equation}
w_{neigh}
=
\frac{
\exp\left(
\operatorname{sim}
(\mathbf{p}^{target},\mathbf{p}^{neigh})
/
T_{\mathrm{temp}}
\right)
}{
\sum_{\mathbf{c}^{s}\in\mathcal{S}}
\exp\left(
\operatorname{sim}
(\mathbf{p}^{target},\mathbf{p}^{s})
/
T_{\mathrm{temp}}
\right)
}.
\end{equation}
Here, $T_{\mathrm{temp}}>0$ is a temperature parameter controlling
the sharpness of the sampling distribution. A smaller value places
greater emphasis on the most similar contexts, whereas a larger value
produces a smoother distribution. A source context is then sampled
from $\mathcal{S}$ according to $w_{neigh}$.

\begin{table}[h]
    \centering
    \vspace{-1ex}
    \caption{Hyperparameter settings of \proposed~for each dataset.}
    \label{tab:hyperparameters}
    \vspace{-2ex}
    \resizebox{\columnwidth}{!}{%
    \begin{tabular}{lcccccc}
        \toprule
        & \textbf{MIMIC-III}
        & \textbf{PTB-XL}
        & \textbf{Home Credit}
        & \textbf{Sleep-EDF}
        & \textbf{OpenPack}
        & \textbf{SK hynix FDC} \\
        \midrule
        Learning Rate ($\eta$)
        & 0.0005 & 0.0005 & 0.0005 & 0.0001 & 0.0001 & 0.001 \\
        
        Batch Size ($b$)
        & 128 & 128 & 128 & 64 & 64 & 128 \\
        
        Threshold Parameter ($\beta$)
        & 0.5 & 1 & 2 & 0.5 & 1 & 1 \\
        
        Representation Dimension ($d$)
        & 128 & 256 & 64 & 256 & 128 & 256 \\


        
        \bottomrule
    \end{tabular}%
    }
\vspace{-2ex}
\end{table}
\vspace{-2ex}

\begin{table*}[t]
\centering
\caption{
Performance comparison with additional domain-specific time series encoders (i.e., TST, TS2Vec, PatchTST, and TimeMAE) and time series foundation models (i.e., MOMENT, Chronos, and TimeMoE) across six datasets. Each model is evaluated with and without \proposed. Gray-shaded rows indicate the results of \proposed, with relative changes over each backbone shown in parentheses. Metrics include Accuracy, F1-score, AUROC, and AUPRC.
}
\label{tab:full_table}

\providecommand{\stackval}[2]{}
\renewcommand{\stackval}[2]{%
    \begin{tabular}{@{}c@{}}
        #1\\[-0.2ex]
        \scriptsize{(#2)}
    \end{tabular}%
}

\resizebox{\textwidth}{!}{%
\begin{tabular}{l*{24}{c}}
\toprule
\multirow{2}{*}{\textbf{Method}}
& \multicolumn{4}{c}{\textbf{MIMIC-III}}
& \multicolumn{4}{c}{\textbf{PTB-XL}}
& \multicolumn{4}{c}{\textbf{Home Credit}}
& \multicolumn{4}{c}{\textbf{Sleep-EDF}}
& \multicolumn{4}{c}{\textbf{OpenPack}}
& \multicolumn{4}{c}{\textbf{SK hynix FDC}} \\
\cmidrule(lr){2-5}
\cmidrule(lr){6-9}
\cmidrule(lr){10-13}
\cmidrule(lr){14-17}
\cmidrule(lr){18-21}
\cmidrule(lr){22-25}
& \textbf{Acc} & \textbf{F1} & \textbf{AUROC} & \textbf{AUPRC}
& \textbf{Acc} & \textbf{F1} & \textbf{AUROC} & \textbf{AUPRC}
& \textbf{Acc} & \textbf{F1} & \textbf{AUROC} & \textbf{AUPRC}
& \textbf{Acc} & \textbf{F1} & \textbf{AUROC} & \textbf{AUPRC}
& \textbf{Acc} & \textbf{F1} & \textbf{AUROC} & \textbf{AUPRC}
& \textbf{Acc} & \textbf{F1} & \textbf{AUROC} & \textbf{AUPRC} \\
\midrule

\rowcolor{blue!8}
\multicolumn{25}{l}{\textbf{Domain-specific Encoder}} \\
\addlinespace

TST
& 0.8639 & 0.5584 & 0.7969 & 0.5621
& 0.4882 & 0.3979 & 0.7138 & 0.4024
& 0.8538 & 0.4524 & 0.5311 & 0.4258
& 0.5860 & 0.5075 & 0.8310 & 0.5580
& 0.5372 & 0.5471 & 0.9070 & 0.6153
& 0.9521 & 0.4964 & 0.7727 & 0.4483 \\

\rowcolor{gray!15}
TST + \proposed
& \stackval{0.8932}{+3.39\%}
& \stackval{0.7839}{+40.38\%}
& \stackval{0.8994}{+12.86\%}
& \stackval{0.8527}{+51.70\%}
& \stackval{0.6579}{+34.76\%}
& \stackval{0.5879}{+47.75\%}
& \stackval{0.8964}{+25.58\%}
& \stackval{0.6488}{+61.23\%}
& \stackval{0.9203}{+7.79\%}
& \stackval{0.6683}{+47.72\%}
& \stackval{0.8249}{+55.32\%}
& \stackval{0.7123}{+67.29\%}
& \stackval{0.8314}{+41.88\%}
& \stackval{0.7776}{+53.22\%}
& \stackval{0.9530}{+14.68\%}
& \stackval{0.7752}{+38.92\%}
& \stackval{0.6589}{+22.65\%}
& \stackval{0.6993}{+27.82\%}
& \stackval{0.9238}{+1.85\%}
& \stackval{0.7831}{+27.27\%}
& \stackval{0.9747}{+2.37\%}
& \stackval{0.8150}{+64.18\%}
& \stackval{0.9640}{+24.76\%}
& \stackval{0.9702}{+116.42\%} \\

TS2Vec
& 0.8937 & 0.5325 & 0.7638 & 0.5327
& 0.5136 & 0.4337 & 0.7508 & 0.4228
& 0.8488 & 0.4492 & 0.5103 & 0.4374
& 0.5635 & 0.5102 & 0.8254 & 0.5464
& 0.6789 & 0.6871 & 0.9074 & 0.7346
& 0.9397 & 0.4976 & 0.7538 & 0.4568 \\

\rowcolor{gray!15}
TS2Vec + \proposed
& \stackval{0.8939}{+0.02\%}
& \stackval{0.7747}{+45.48\%}
& \stackval{0.9047}{+18.45\%}
& \stackval{0.8129}{+52.60\%}
& \stackval{0.6538}{+27.30\%}
& \stackval{0.6027}{+38.97\%}
& \stackval{0.8814}{+17.39\%}
& \stackval{0.6442}{+52.37\%}
& \stackval{0.9489}{+11.79\%}
& \stackval{0.6598}{+46.88\%}
& \stackval{0.8297}{+62.59\%}
& \stackval{0.7248}{+65.71\%}
& \stackval{0.8022}{+42.36\%}
& \stackval{0.7727}{+51.45\%}
& \stackval{0.9428}{+14.22\%}
& \stackval{0.7717}{+41.23\%}
& \stackval{0.7387}{+8.81\%}
& \stackval{0.7727}{+12.46\%}
& \stackval{0.9314}{+2.64\%}
& \stackval{0.8137}{+10.77\%}
& \stackval{0.9584}{+1.99\%}
& \stackval{0.8089}{+62.56\%}
& \stackval{0.9673}{+28.32\%}
& \stackval{0.8774}{+92.08\%} \\

PatchTST
& 0.8739 & 0.5670 & 0.6591 & 0.5038
& 0.4223 & 0.2473 & 0.6038 & 0.2931
& 0.8838 & 0.4691 & 0.4886 & 0.4021
& 0.4289 & 0.4507 & 0.7721 & 0.4602
& 0.6471 & 0.6002 & 0.8836 & 0.6418
& 0.9535 & 0.4968 & 0.7627 & 0.4538 \\

\rowcolor{gray!15}
PatchTST + \proposed
& \stackval{0.9044}{+3.49\%}
& \stackval{0.7912}{+39.54\%}
& \stackval{0.9039}{+37.14\%}
& \stackval{0.8442}{+67.57\%}
& \stackval{0.6535}{+54.75\%}
& \stackval{0.5228}{+111.40\%}
& \stackval{0.8379}{+38.77\%}
& \stackval{0.5939}{+102.63\%}
& \stackval{0.9435}{+6.75\%}
& \stackval{0.6838}{+45.77\%}
& \stackval{0.8032}{+64.39\%}
& \stackval{0.6949}{+72.82\%}
& \stackval{0.7812}{+82.14\%}
& \stackval{0.7399}{+64.17\%}
& \stackval{0.9198}{+19.13\%}
& \stackval{0.7374}{+60.23\%}
& \stackval{0.7004}{+8.24\%}
& \stackval{0.7533}{+25.51\%}
& \stackval{0.9143}{+3.47\%}
& \stackval{0.7948}{+23.84\%}
& \stackval{0.9636}{+1.06\%}
& \stackval{0.8110}{+63.24\%}
& \stackval{0.9379}{+22.97\%}
& \stackval{0.8749}{+92.79\%} \\

TimeMAE
& 0.8831 & 0.5482 & 0.7030 & 0.5002
& 0.3312 & 0.3079 & 0.6277 & 0.2894
& 0.8241 & 0.4315 & 0.5138 & 0.4058
& 0.3144 & 0.3004 & 0.6626 & 0.3137
& 0.3191 & 0.3207 & 0.7861 & 0.3349
& 0.9368 & 0.4912 & 0.7649 & 0.4502 \\

\rowcolor{gray!15}
TimeMAE + \proposed
& \stackval{0.9002}{+1.94\%}
& \stackval{0.7971}{+45.40\%}
& \stackval{0.9022}{+28.34\%}
& \stackval{0.8387}{+67.67\%}
& \stackval{0.6538}{+97.40\%}
& \stackval{0.5698}{+85.06\%}
& \stackval{0.8711}{+38.78\%}
& \stackval{0.6247}{+115.86\%}
& \stackval{0.8702}{+5.59\%}
& \stackval{0.6499}{+50.61\%}
& \stackval{0.7937}{+54.48\%}
& \stackval{0.6886}{+69.69\%}
& \stackval{0.7649}{+143.29\%}
& \stackval{0.6817}{+126.93\%}
& \stackval{0.9047}{+36.54\%}
& \stackval{0.6996}{+123.02\%}
& \stackval{0.5830}{+82.70\%}
& \stackval{0.5892}{+83.72\%}
& \stackval{0.8799}{+11.93\%}
& \stackval{0.6739}{+101.22\%}
& \stackval{0.9694}{+3.48\%}
& \stackval{0.8031}{+63.50\%}
& \stackval{0.9582}{+25.27\%}
& \stackval{0.8703}{+93.31\%} \\

\midrule
\rowcolor{blue!8}
\multicolumn{25}{l}{\textbf{Time Series Foundation Model}} \\
\addlinespace

MOMENT
& 0.8794 & 0.4668 & 0.7949 & 0.4897
& 0.6103 & 0.4873 & 0.8002 & 0.4989
& 0.8164 & 0.4252 & 0.6135 & 0.4231
& 0.7212 & 0.6778 & 0.9208 & 0.7371
& 0.7198 & 0.6821 & 0.9111 & 0.7319
& 0.9647 & 0.5103 & 0.8006 & 0.4411 \\

\rowcolor{gray!15}
MOMENT + \proposed
& \stackval{0.8796}{+0.02\%}
& \stackval{0.7812}{+67.35\%}
& \stackval{0.8937}{+12.43\%}
& \stackval{0.8579}{+75.19\%}
& \stackval{0.6572}{+7.68\%}
& \stackval{0.6421}{+31.77\%}
& \stackval{0.8828}{+10.32\%}
& \stackval{0.6733}{+34.96\%}
& \stackval{0.8939}{+9.49\%}
& \stackval{0.6811}{+60.18\%}
& \stackval{0.8134}{+32.58\%}
& \stackval{0.6939}{+64.00\%}
& \stackval{0.8702}{+20.66\%}
& \stackval{0.8322}{+22.78\%}
& \stackval{0.9747}{+5.85\%}
& \stackval{0.8352}{+13.31\%}
& \stackval{0.7548}{+4.86\%}
& \stackval{0.7821}{+14.66\%}
& \stackval{0.9426}{+3.46\%}
& \stackval{0.8203}{+12.08\%}
& \stackval{0.9722}{+0.78\%}
& \stackval{0.8025}{+57.26\%}
& \stackval{0.9577}{+19.62\%}
& \stackval{0.8492}{+92.52\%} \\

Chronos
& 0.8638 & 0.4684 & 0.7959 & 0.4729
& 0.5833 & 0.4787 & 0.8095 & 0.5288
& 0.8231 & 0.4307 & 0.6292 & 0.4134
& 0.7044 & 0.6389 & 0.8698 & 0.6566
& 0.7108 & 0.6397 & 0.8938 & 0.7211
& 0.9631 & 0.5098 & 0.8277 & 0.4435 \\

\rowcolor{gray!15}
Chronos + \proposed
& \stackval{0.8739}{+1.17\%}
& \stackval{0.7955}{+69.83\%}
& \stackval{0.8955}{+12.51\%}
& \stackval{0.8739}{+84.80\%}
& \stackval{0.6238}{+6.94\%}
& \stackval{0.6330}{+32.23\%}
& \stackval{0.8999}{+11.17\%}
& \stackval{0.6978}{+31.96\%}
& \stackval{0.8492}{+3.17\%}
& \stackval{0.6924}{+60.76\%}
& \stackval{0.8215}{+30.56\%}
& \stackval{0.6799}{+64.47\%}
& \stackval{0.8721}{+23.81\%}
& \stackval{0.8122}{+27.12\%}
& \stackval{0.9583}{+10.17\%}
& \stackval{0.8226}{+25.28\%}
& \stackval{0.7432}{+4.56\%}
& \stackval{0.7631}{+19.29\%}
& \stackval{0.9370}{+4.83\%}
& \stackval{0.8156}{+13.10\%}
& \stackval{0.9737}{+1.10\%}
& \stackval{0.7939}{+55.73\%}
& \stackval{0.9529}{+15.13\%}
& \stackval{0.8800}{+98.42\%} \\

TimeMoE
& 0.8667 & 0.4743 & 0.7790 & 0.4658
& 0.5348 & 0.4311 & 0.7724 & 0.4589
& 0.8201 & 0.4283 & 0.6284 & 0.4079
& 0.6963 & 0.6033 & 0.8573 & 0.6324
& 0.6834 & 0.6802 & 0.9061 & 0.7286
& 0.9596 & 0.4988 & 0.7902 & 0.4577 \\

\rowcolor{gray!15}
TimeMoE + \proposed
& \stackval{0.8849}{+2.10\%}
& \stackval{0.8013}{+68.94\%}
& \stackval{0.9101}{+16.83\%}
& \stackval{0.8749}{+87.83\%}
& \stackval{0.6573}{+22.91\%}
& \stackval{0.6174}{+43.22\%}
& \stackval{0.8902}{+15.25\%}
& \stackval{0.6733}{+46.72\%}
& \stackval{0.8644}{+5.40\%}
& \stackval{0.6879}{+60.61\%}
& \stackval{0.7967}{+26.78\%}
& \stackval{0.6804}{+66.81\%}
& \stackval{0.8533}{+22.55\%}
& \stackval{0.8033}{+33.15\%}
& \stackval{0.9525}{+11.10\%}
& \stackval{0.8149}{+28.86\%}
& \stackval{0.7348}{+7.52\%}
& \stackval{0.7488}{+10.09\%}
& \stackval{0.9301}{+2.65\%}
& \stackval{0.8080}{+10.90\%}
& \stackval{0.9735}{+1.45\%}
& \stackval{0.8029}{+60.97\%}
& \stackval{0.9422}{+19.24\%}
& \stackval{0.8828}{+92.88\%} \\

\bottomrule
\end{tabular}%
}
\end{table*}

\section{Implementation Details}\label{app: implementation_details}
\vspace{-2ex}
\noindent\paragraph{Tail Generator Specification.}
The tail generator is composed of two main sub-modules: the transition encoder (i.e., $\text{T-ENC}(\cdot)$) and the transition decoder (i.e., $\text{T-DEC}(\cdot)$). Both sub-modules adopt a shared architectural backbone based on Residual MLP (ResMLP) blocks. Each ResMLP block consists of a Layer Normalization layer followed by a two-layer multilayer perceptron with GELU activation and Dropout, which together promote stable optimization and effective regularization.
The transition encoder $\text{T-ENC}(\cdot)$ is responsible for encoding the semantic interaction between head and tail instances into a latent representation. Concretely, the input features are first projected through a linear layer and subsequently processed by two stacked ResMLP blocks, yielding the latent transition vector $\delta$. The transition decoder $\text{T-DEC}(\cdot)$ then reconstructs the target tail representation in a residual fashion. Using an identical ResMLP configuration, it predicts a residual offset that is added to the input canvas representation to obtain the synthesized tail representation.
\vspace{-1ex}

\noindent\paragraph{Classifier Specification.}
The classifier (i.e., $G(\cdot)$) is designed as a Multi-Layer Perceptron (MLP) that processes the concatenated representation of the intrinsic time series features (i.e., $\mathbf{z}$) and the learned contextual prompts (i.e., $\mathbf{p}$). The network comprises a stack of identical building blocks to extract high-level discriminative features. Each block sequentially applies a linear transformation, Layer Normalization, and ReLU activation, followed by Dropout to ensure training stability and prevent overfitting. The final output is generated via a linear projection layer that maps the refined features to the target class logits.
\vspace{-1ex}
\noindent\paragraph{Parameters.}
The model was trained using the AdamW optimizer. For hyperparameter tuning, we performed a grid search over the following ranges: the dimension of time series embeddings $d \in \{64, 128, 256, 512\}$, the learning rate $\eta \in \{0.001, 0.0005, 0.0001, 0.00005\}$, and the adaptive threshold parameter $\beta \in \{0.5, 1.0, 1.5, 2.0, 2.5, 3.0\}$. The detailed selected hyperparameters for all datasets are reported in Table~\ref{tab:hyperparameters}.
All experiments are conducted on a 48GB NVIDIA RTX A6000.

\section{Additional Results}
\label{app: additional_results}

\subsection{Extended Results of Table~\ref{tab: main}}
\label{app: full table}

In Table \ref{tab:full_table}, we present additional performance comparisons involving four domain-specific time series encoders (\textbf{TST} \cite{zerveas2021transformer}, \textbf{TS2Vec} \cite{yue2022ts2vec}, \textbf{PatchTST} \cite{nie2022time}, \textbf{TimeMAE} \cite{cheng2023timemae}) and three time series foundation models (\textbf{MOMENT} \cite{goswami2024moment}, \textbf{Chronos} \cite{ansari2024chronos}, \textbf{TimeMoE} \cite{shi2024time}). These results further support our observations in Section \ref{sec: observation}, demonstrating the backbone-agnostic effectiveness of \proposed~in leveraging categorical exogenous features.

\vspace{-1ex}

\vspace{-1ex}

\begin{table}[h]
    \centering
    \caption{Spearman correlation between contextual prompt similarity and time-series distributional similarity across six datasets.}
    \label{tab:similarity_correlation}
    \vspace{-1ex}
    \resizebox{1.0\columnwidth}{!}{%
    \begin{tabular}{lcccccc}
        \toprule
        \textbf{Statistic}
        & \textbf{MIMIC-III}
        & \textbf{PTB-XL}
        & \textbf{Home Credit}
        & \textbf{Sleep-EDF}
        & \textbf{OpenPack}
        & \textbf{SK hynix FDC} \\
        \midrule
        Spearman's $\rho$
        & 0.477 & 0.469 & 0.502 & 0.613 & 0.597 & 0.528 \\
        $p$-value
        & 0.0004 & 0.0002 & 0.0002 & 0.0002 & 0.0003 & 0.0003 \\
        \bottomrule
    \end{tabular}%
    }
    \vspace{-3ex}
\end{table}
\vspace{-1ex}

\begin{table*}[t]
\centering
\vspace{-1ex}
\caption{Performance comparison of time series classification models with and without contextual information on the MIMIC-III, PTB-XL, Home Credit, Sleep-EDF, OpenPack, and SK hynix FDC datasets. For each model, the first row reports the original context-agnostic result in Table~\ref{tab: main}, while the gray-shaded second row reports the result after context integration, with the relative change shown in parentheses. Metrics include Accuracy, F1-score, AUROC, and AUPRC.}
\label{tab: tsc_baselines}
\vspace{-2.5ex}

\providecommand{\stackval}[2]{}
\renewcommand{\stackval}[2]{%
    \begin{tabular}{@{}c@{}}
        #1\\
        \scriptsize{(#2)}
    \end{tabular}%
}

\resizebox{\textwidth}{!}{%
\begin{tabular}{lcccccccccccccccccccccccc}
\toprule
\multirow{2}{*}{\textbf{Method}}
& \multicolumn{4}{c}{\textbf{MIMIC-III}}
& \multicolumn{4}{c}{\textbf{PTB-XL}}
& \multicolumn{4}{c}{\textbf{Home Credit}}
& \multicolumn{4}{c}{\textbf{Sleep-EDF}}
& \multicolumn{4}{c}{\textbf{OpenPack}}
& \multicolumn{4}{c}{\textbf{SK hynix FDC}} \\
\cmidrule(lr){2-5}
\cmidrule(lr){6-9}
\cmidrule(lr){10-13}
\cmidrule(lr){14-17}
\cmidrule(lr){18-21}
\cmidrule(lr){22-25}

& \textbf{Acc} & \textbf{F1} & \textbf{AUROC} & \textbf{AUPRC}
& \textbf{Acc} & \textbf{F1} & \textbf{AUROC} & \textbf{AUPRC}
& \textbf{Acc} & \textbf{F1} & \textbf{AUROC} & \textbf{AUPRC}
& \textbf{Acc} & \textbf{F1} & \textbf{AUROC} & \textbf{AUPRC}
& \textbf{Acc} & \textbf{F1} & \textbf{AUROC} & \textbf{AUPRC}
& \textbf{Acc} & \textbf{F1} & \textbf{AUROC} & \textbf{AUPRC} \\
\midrule

ResNet
& 0.8783 & 0.7129 & 0.8264 & 0.7295
& 0.6507 & 0.5328 & 0.8628 & 0.5923
& 0.8994 & 0.5135 & 0.5747 & 0.5166
& 0.7407 & 0.6769 & 0.8786 & 0.6590
& 0.4377 & 0.4260 & 0.7486 & 0.4055
& 0.9562 & 0.6592 & 0.8464 & 0.6608 \\

\rowcolor{gray!15}
ResNet + Context
& \stackval{0.8817}{+0.4\%}
& \stackval{0.7213}{+1.2\%}
& \stackval{0.8265}{+0.0\%}
& \stackval{0.7391}{+1.3\%}
& \stackval{0.6508}{+0.0\%}
& \stackval{0.5264}{-1.2\%}
& \stackval{0.8613}{-0.2\%}
& \stackval{0.5870}{-0.9\%}
& \stackval{0.8912}{-0.9\%}
& \stackval{0.5166}{+0.6\%}
& \stackval{0.5972}{+3.9\%}
& \stackval{0.5211}{+0.9\%}
& \stackval{0.7428}{+0.3\%}
& \stackval{0.6756}{-0.2\%}
& \stackval{0.8794}{+0.1\%}
& \stackval{0.6613}{+0.3\%}
& \stackval{0.4443}{+1.5\%}
& \stackval{0.4372}{+2.6\%}
& \stackval{0.7489}{+0.0\%}
& \stackval{0.4177}{+3.0\%}
& \stackval{0.9675}{+1.2\%}
& \stackval{0.7995}{+21.3\%}
& \stackval{0.9381}{+10.8\%}
& \stackval{0.8301}{+25.6\%} \\
\addlinespace

InceptionTime
& 0.8947 & 0.7343 & 0.8487 & 0.7715
& 0.6728 & 0.5634 & 0.8733 & 0.6167
& 0.8879 & 0.5178 & 0.5761 & 0.5164
& 0.7567 & 0.6933 & 0.9085 & 0.7067
& 0.5657 & 0.5846 & 0.8163 & 0.6099
& 0.9633 & 0.7121 & 0.8846 & 0.7277 \\

\rowcolor{gray!15}
InceptionTime + Context
& \stackval{0.8977}{+0.3\%}
& \stackval{0.7451}{+1.5\%}
& \stackval{0.8623}{+1.6\%}
& \stackval{0.7846}{+1.7\%}
& \stackval{0.6745}{+0.3\%}
& \stackval{0.5658}{+0.4\%}
& \stackval{0.8775}{+0.5\%}
& \stackval{0.6228}{+1.0\%}
& \stackval{0.8891}{+0.1\%}
& \stackval{0.5204}{+0.5\%}
& \stackval{0.6084}{+5.6\%}
& \stackval{0.5240}{+1.5\%}
& \stackval{0.7549}{-0.2\%}
& \stackval{0.6908}{-0.4\%}
& \stackval{0.9077}{-0.1\%}
& \stackval{0.7033}{-0.5\%}
& \stackval{0.5679}{+0.4\%}
& \stackval{0.5901}{+0.9\%}
& \stackval{0.8185}{+0.3\%}
& \stackval{0.6200}{+1.7\%}
& \stackval{0.9682}{+0.5\%}
& \stackval{0.7931}{+11.4\%}
& \stackval{0.9293}{+5.1\%}
& \stackval{0.8186}{+12.5\%} \\
\addlinespace

MiniRocket
& 0.8282 & 0.6791 & 0.8144 & 0.7196
& 0.6491 & 0.5438 & 0.8426 & 0.5541
& 0.8571 & 0.5136 & 0.5431 & 0.5103
& 0.7443 & 0.6700 & 0.8727 & 0.6576
& 0.5802 & 0.6049 & 0.8019 & 0.6129
& 0.9450 & 0.6284 & 0.7650 & 0.5975 \\

\rowcolor{gray!15}
MiniRocket + Context
& \stackval{0.8483}{+2.4\%}
& \stackval{0.6941}{+2.2\%}
& \stackval{0.8147}{+0.0\%}
& \stackval{0.6832}{-5.1\%}
& \stackval{0.6523}{+0.5\%}
& \stackval{0.5465}{+0.5\%}
& \stackval{0.8458}{+0.4\%}
& \stackval{0.5592}{+0.9\%}
& \stackval{0.8519}{-0.6\%}
& \stackval{0.5115}{-0.4\%}
& \stackval{0.5342}{-1.6\%}
& \stackval{0.5079}{-0.5\%}
& \stackval{0.7414}{-0.4\%}
& \stackval{0.6680}{-0.3\%}
& \stackval{0.8757}{+0.3\%}
& \stackval{0.6462}{-1.7\%}
& \stackval{0.5818}{+0.3\%}
& \stackval{0.6032}{-0.3\%}
& \stackval{0.8176}{+2.0\%}
& \stackval{0.6139}{+0.2\%}
& \stackval{0.9565}{+1.2\%}
& \stackval{0.7225}{+15.0\%}
& \stackval{0.8805}{+15.1\%}
& \stackval{0.7143}{+19.5\%} \\
\addlinespace

ModernTCN
& 0.8908 & 0.7291 & 0.8392 & 0.7440
& 0.5027 & 0.3357 & 0.6941 & 0.3515
& 0.8939 & 0.5153 & 0.5479 & 0.5106
& 0.7350 & 0.6715 & 0.8792 & 0.6380
& 0.5383 & 0.5741 & 0.7804 & 0.5764
& 0.9552 & 0.6831 & 0.8538 & 0.6835 \\

\rowcolor{gray!15}
ModernTCN + Context
& \stackval{0.8892}{-0.2\%}
& \stackval{0.7299}{+0.1\%}
& \stackval{0.8497}{+1.3\%}
& \stackval{0.7350}{-1.2\%}
& \stackval{0.5040}{+0.3\%}
& \stackval{0.3361}{+0.1\%}
& \stackval{0.6957}{+0.2\%}
& \stackval{0.3551}{+1.0\%}
& \stackval{0.8997}{+0.6\%}
& \stackval{0.5136}{-0.3\%}
& \stackval{0.5866}{+7.1\%}
& \stackval{0.5179}{+1.4\%}
& \stackval{0.7382}{+0.4\%}
& \stackval{0.6748}{+0.5\%}
& \stackval{0.8789}{+0.0\%}
& \stackval{0.6459}{+1.2\%}
& \stackval{0.5334}{-0.9\%}
& \stackval{0.5686}{-1.0\%}
& \stackval{0.7820}{+0.2\%}
& \stackval{0.5729}{-0.6\%}
& \stackval{0.9662}{+1.2\%}
& \stackval{0.7949}{+16.4\%}
& \stackval{0.9326}{+9.2\%}
& \stackval{0.8288}{+21.3\%} \\
\bottomrule
\end{tabular}%
}
\vspace{-2ex}
\end{table*}

\subsection{Validation of Similarity-Based Cross-Context Transfer}
\label{app:similarity_validation}

The similarity-based cross-context transfer mechanism of
\proposed~is based on the assumption that contexts with similar
prompt representations are also likely to exhibit similar time-series
distributions. To empirically examine this assumption, we compute
the Spearman rank correlation between contextual prompt similarities
and the corresponding time-series distributional similarities for
each dataset. Specifically, for each pair of contexts, we compute the
Maximum Mean Discrepancy (MMD) between their temporal
representation distributions and define the time-series
distributional similarity as the negative MMD value. Thus, a larger
value of $-\mathrm{MMD}$ indicates greater similarity between the
two context-specific distributions. Spearman correlation is then
used to assess whether the relative ordering of contextual prompt
similarities is consistent with that of the corresponding
time-series distributional similarities.

As reported in Table~\ref{tab:similarity_correlation}, all six
datasets exhibit statistically significant positive correlations.
The Spearman correlation coefficients range from 0.469 to 0.613,
with all $p$-values below 0.001. These results indicate that context
pairs with more similar prompt representations tend to exhibit
greater similarity in their time-series distributions. The
consistent direction and statistical significance of the
correlations across all datasets demonstrate that the learned
contextual prompts capture information meaningfully associated
with the underlying time-series distributions. This empirical
relationship supports the use of contextual prompt similarity as a
criterion for cross-context transfer.

\subsection{Context Integration into Time Series Classification Baselines}
\label{app:context_augmented_tsc}

To investigate whether the effectiveness of \proposed~can be attributed solely to the inclusion of categorical information, we construct context-aware variants of the representative time series classification baselines reported in Table~\ref{tab: main}. Specifically, the categorical attributes are incorporated into each baseline within a jointly optimized framework. These variants provide conventional context-integration baselines without employing the decoupled context learning and context-guided augmentation components of \proposed.

The results are reported in Table~\ref{tab: tsc_baselines}. Compared with their context-agnostic counterparts, incorporating categorical attributes allows the time series classification baselines to exploit auxiliary contextual cues. However, the resulting improvements are limited and inconsistent. Performance often remains nearly unchanged and even decreases for several datasets and evaluation metrics. Moreover, these context-augmented variants remain substantially less effective overall than \proposed. This indicates that simply providing categorical information does not reliably improve classification when the model does not explicitly account for context-dependent decision boundaries.

These results suggest that merely incorporating categorical information is insufficient to fully address decision-boundary and class-distribution heterogeneity. Under decision-boundary heterogeneity, joint optimization may favor a compromised global decision boundary rather than explicitly capturing the distinct class-conditional distributions associated with individual context groups. Consequently, conventional context integration may produce little improvement or even degrade performance when similar temporal patterns require different predictions across contexts. Furthermore, conventional context integration does not explicitly account for heterogeneous class distributions across contexts. In contrast, \proposed~decouples contextual representation learning from downstream classification and employs context-guided augmentation to mitigate group-specific imbalance. The advantage of \proposed~therefore arises not simply from the availability of categorical information, but from explicitly modeling and addressing the context-dependent heterogeneity inherent in real-world time series data.

\subsection{Measurement of Context Heterogeneity}
\label{app:heterogeneity_measurement}

We quantify decision-boundary and class-distribution heterogeneity
for each context group $c_l\in\mathcal{C}$ using only the training
split. The resulting scores are used to rank the context groups for
the group-wise evaluation reported in
Table~\ref{tab:groupwise_heterogeneity}.

\paragraph{Decision-boundary heterogeneity.}
We measure how much the class-conditional geometry of a context
differs from that of the remaining contexts in a shared temporal
representation space. Given $z_i=E(x_i)$, the prototype of class
$y_k$ within context $c_l$ is defined as
\begin{equation}
    \boldsymbol{\mu}_{l,k}
    =
    \frac{1}{N_{l,k}}
    \sum_{\substack{i:\,c_i=c_l\\y_i=y_k}} z_i,
\end{equation}
where $N_{l,k}$ denotes the number of samples belonging to class
$y_k$ in context $c_l$. We similarly define
$\boldsymbol{\mu}_{\neg l,k}$ using samples from all contexts other
than $c_l$.

For a reference representation $z$, let
$s_{l,k}(z)=\operatorname{sim}(z,\boldsymbol{\mu}_{l,k})$, where
$\operatorname{sim}(\cdot,\cdot)$ denotes cosine similarity. The
prototype-induced equal-prior assignment distribution is
\begin{equation}
    q_l(y_k\mid z)
    =
    \frac{\exp(s_{l,k}(z))}
    {\sum_{r=1}^{K}\exp(s_{l,r}(z))}.
\end{equation}
The corresponding distribution $q_{\neg l}(\cdot\mid z)$ is
constructed using the prototypes of the remaining contexts. We
define the decision-boundary heterogeneity score as
\begin{equation}
    H_{\mathrm{DB}}(c_l)
    =
    \frac{1}{|\mathcal{R}|}
    \sum_{z\in\mathcal{R}}
    \operatorname{JSD}
    \left(
        q_l(\cdot\mid z)
        \,\|\,
        q_{\neg l}(\cdot\mid z)
    \right),
\end{equation}
where $\mathcal{R}$ is a common class-balanced reference set.
Equal-prior assignments and the class-balanced reference set reduce
the influence of class-frequency differences. A larger score
indicates that the prototype-induced class assignments of $c_l$
differ more substantially from those of the remaining contexts.

\paragraph{Class-distribution heterogeneity.}
For each context $c_l$, we define its empirical class distribution
$\boldsymbol{\pi}_l\in\mathbb{R}^{K}$ as
\begin{equation}
    \pi_{l,k}
    =
    \frac{N_{l,k}}
    {\sum_{r=1}^{K}N_{l,r}}.
\end{equation}
We similarly construct $\boldsymbol{\pi}_{\neg l}$ using samples
from all contexts other than $c_l$. The class-distribution
heterogeneity score is then defined as
\begin{equation}
    H_{\mathrm{CD}}(c_l)
    =
    \operatorname{JSD}
    \left(
        \boldsymbol{\pi}_l
        \,\|\,
        \boldsymbol{\pi}_{\neg l}
    \right).
\end{equation}
A larger value indicates that the class proportions of $c_l$ deviate
more strongly from those observed across the remaining contexts.

\clearpage
\section{Pseudocode}
\label{app: pseudocode}

\vfill
\newpage

\begin{algorithm}[h]
  \caption{TS-C3: The Overall Algorithm}
  \label{alg: pseudo}
  \begin{algorithmic}[1]
    \Require Train data $(\mathbf{x}, \mathbf{c}, y) \in\mathcal{D}_{train}$
    \Ensure Class label $\hat{y}$

    \vspace{1.0em}
    \Statex \textcolor{blue}{\textbf{Phase 1: Temporal Information}}
    \If{Use Pre-trained Foundation Model}
        \State \textbf{Load} Time Series Foundation Model $E(\cdot)$
    \Else
        \State \textbf{Pretrain} domain specific encoder $E(\cdot)$
    \EndIf
    \State \textbf{Extract} temporal representation: $\mathbf{z} \gets E(\mathbf{x})$

    \vspace{1.0em}
    \Statex \textcolor{blue}{\textbf{Phase 2-1: Contextual Prompt Construction}}
    \Statex \textcolor{violet}{\textbf{Freeze}}: Temporal encoder $E(\cdot)$
    \Statex \textcolor{violet}{\textbf{Train}}: 
    \Statex \hspace{\algorithmicindent} Embedding matrices $\{\mathbf{E}_m\}^M_{m=1}$, Aggregation network $\mathcal{F}$
    \State \textbf{Generate} contextual prompt:
    \Statex \hspace{\algorithmicindent}  $\mathbf{p} \gets \mathcal{F}(\text{Concat}(\mathbf{e}_1, \mathbf{e}_2,\dots,\mathbf{e}_M))$
    \State \textbf{Sample} negative prompts: $\bar{\mathbf{p}}\sim\mathcal{B}$ 
    \State \textbf{Calculate} $\mathcal{L}_\text{prompt}=\text{Prompt Loss}(\mathbf{p},\bar{\mathbf{p}})$ \Comment{Equation~\eqref{eq: ranking_loss}}

    \vspace{1.0em}
    \Statex \textcolor{blue}{\textbf{Phase 2-2: Context-guided Augmentation}}
    \State \textcolor{orange}{/* Training the Tail Generator */}
    \Statex \textcolor{violet}{\textbf{Freeze}}: $E(\cdot)$
    \Statex \textcolor{violet}{\textbf{Train}}: 
    \Statex \hspace{\algorithmicindent} $\{\mathbf{E}_m\}^M_{m=1}$, $\mathcal{F}$, Tail class embeddings $\mathbf{W}$
    \Statex \hspace{\algorithmicindent} Transition encoder $\text{T-ENC}(\cdot)$, Transition decoder $\text{T-DEC}(\cdot)$
    \State \textbf{Get} reference, canvas and tail-class temporal representations:
    \Statex \hspace{\algorithmicindent} $\begin{aligned}
        \mathbf{z}^H_{ref} &\gets E(\mathbf{x}^H_{ref}) \\
        \mathbf{z}^H_{canvas} &\gets E(\mathbf{x}^H_{canvas}) \\
        \mathbf{z}^T &\gets E(\mathbf{x}^T)
    \end{aligned}$
    \State \textbf{Retrieve} tail class embedding: $\mathbf{w} \sim \mathbf{W}^{tail}$
    \State \textbf{Calculate} latent transition vector:
    \Statex \hspace{\algorithmicindent} $\delta \gets \text{T-ENC}(\mathbf{p}, \mathbf{w},\mathbf{z}^H_{ref},\mathbf{z}^T)$

    \State \textbf{Synthesize} tail representation:
    \Statex \hspace{\algorithmicindent} $\hat{\mathbf{z}}^T\gets\text{T-DEC}(\mathbf{p}, \mathbf{w},\mathbf{z}^H_{canvas},\delta)$
    \State \textbf{Calculate} $\mathcal{L}_\text{aug}=\text{Augmentation Loss}(\mathbf{z}^T,\hat{\mathbf{z}}^T)$ \Comment{Equation~\eqref{eq: training_encoder_decoder}}

    \vspace{1.0em}
    \State \textcolor{orange}{/* Context-guided Generation via Knowledge Transfer */}
    \Statex \textcolor{violet}{\textbf{Freeze}}: $E(\cdot), \mathcal{F}, \mathbf{W}, \text{T-ENC}(\cdot), \text{T-DEC}(\cdot)$
    \ForAll {$\mathbf{c^{target}}\in \mathcal{C}$}
    \State \textbf{Establish} candidate source set: 
    \Statex \hspace{\algorithmicindent}\hspace{\algorithmicindent} $\mathcal{S}\gets\{\mathbf{c}^{target}\}\cup\{\mathbf{c}^{src}|\text{sim}(\mathbf{p}^{target}, \mathbf{p}^{src})>\tau\}$
    \State \textbf{Calculate} sampling probability:
    \Statex \hspace{\algorithmicindent}\hspace{\algorithmicindent} $w_{neigh}\gets \frac{\text{exp}(\text{sim}(\mathbf{p}^{target}, \mathbf{p}^{neigh})/T_{temp})}{\Sigma_{\mathbf{c}^s\in \mathcal{S}}\text{exp}(\text{sim}(\textbf{p}^{target}, \textbf{p}^s)/T_{temp})}$
    \State \textbf{Sample} source tuple:
    \Statex \hspace{\algorithmicindent}\hspace{\algorithmicindent} $(\mathbf{p}^{neigh},\mathbf{z}^H_{neigh},\mathbf{z}^T_{neigh})\sim(\mathcal{S},w_{neigh})$
    \State \textbf{Calculate} source latent transition vector:
    \Statex \hspace{\algorithmicindent}\hspace{\algorithmicindent} $\delta_{\mathbf{c}^{neigh}} \gets \text{T-ENC}(\mathbf{p}^{neigh}, \mathbf{w},\mathbf{z}^H_{neigh},\mathbf{z}^T_{neigh})$
    \State \textbf{Synthesize} tail representation:
    \Statex \hspace{\algorithmicindent\hspace{\algorithmicindent}} $\tilde{\mathbf{z}}^T\gets\text{T-DEC}(\mathbf{p}^{target}, \mathbf{w},\mathbf{z}^H_{target},\delta_{\mathbf{c}^{neigh}})$
    \State \textbf{Append} augmented sample:
    \Statex \hspace{\algorithmicindent}\hspace{\algorithmicindent} $\mathcal{D}_{train^+}\gets\mathcal{D}_{train} ~\cup~\{\left(\tilde{\mathbf{z}}^T,\mathbf{c},y\right)\}$
    \EndFor

    \vspace{1.0em}
    \Statex \textcolor{blue}{\textbf{Phase 3: Context-aware Classification}}
    \Statex \textcolor{violet}{\textbf{Freeze}}: $E(\cdot), \mathcal{F}, \mathbf{W}, \text{T-ENC}(\cdot), \text{T-DEC}(\cdot)$
    \Statex \textcolor{violet}{\textbf{Train}}: Classifier $G(\cdot)$
    \State \textbf{Sample} data: $(\mathbf{z}^+,\mathbf{c},y)\sim\mathcal{D}_{train^+}$
    \State \textbf{Predict} class label: $\hat{y}\gets G([\mathbf{p} || \mathbf{z^+}])$
    \State \textbf{Calculate} $\mathcal{L}_\text{cls}=\text{Classification Loss}(y, \hat{y})$ \Comment{Equation~\eqref{eq: classification_loss}}
    
    \vspace{1.0em}
    \State \Return Class label: $\hat{y} \gets\text{argmax}(\hat{y})$ 
  \end{algorithmic}
\end{algorithm}

\end{document}